\PassOptionsToPackage{capitalize}{cleveref}
\documentclass[]{ecppreprint}

\newif\ifhtml
\ifdefined\ecpclass\htmlfalse\else\htmltrue\fi
\ifhtml
\usepackage{graphicx}
\usepackage{xcolor}
\usepackage{caption}
\usepackage{subcaption}
\usepackage{booktabs}
\usepackage{multirow}
\usepackage{bm}
\usepackage{placeins}
\usepackage[round,authoryear]{natbib}
\usepackage{hyperref}
\usepackage[noabbrev,nameinlink]{cleveref}
\definecolor{accent}{HTML}{0B5C8C}
\newcommand{\htmlauthors}{%
Chen Lin$^{1}$, Hongwei Wang$^{1}$, Yiyang Tu$^{2}$, Jiacheng Zhou$^{3}$, Shuangkang Fang$^{4,*}$, Bin Li$^{5,*}$\\
$^{1}$Tongji University, $^{2}$Zhejiang University of Technology, $^{3}$Fudan University,\\
$^{4}$Beihang University, $^{5}$Shenzhen Institutes of Advanced Technology\\
$^{*}$Corresponding authors}

\newcommand{\beginappendix}{\appendix}
\newcommand{\startcontents}[1][]{}
\newcommand{\printcontents}[4][]{}
\fi
\newcommand{\sidewidth}[1]{#1\textwidth}
\ifhtml\renewcommand{\sidewidth}[1]{\textwidth}\fi

\usepackage{amsmath}
\usepackage{amssymb}
\usepackage{mathtools}
\usepackage{array}
\usepackage{enumitem}
\usepackage{wrapfig}
\ifhtml\newenvironment{adjustbox}[1]{}{}\else\usepackage{adjustbox}\fi
\ifhtml\else\usepackage{capt-of}\fi
\usepackage{xspace}
\usepackage{afterpage}
\ifhtml\else\usepackage{titletoc}\fi
\usepackage{xurl}

\renewcommand{\topfraction}{0.9}
\renewcommand{\textfraction}{0.08}
\ifhtml\else
\makeatletter
\g@addto@macro\normalsize{%
  \setlength{\abovedisplayskip}{11pt plus 3pt minus 3pt}%
  \setlength{\belowdisplayskip}{11pt plus 3pt minus 3pt}%
  \setlength{\abovedisplayshortskip}{6pt plus 3pt}%
  \setlength{\belowdisplayshortskip}{8pt plus 3pt minus 2pt}}
\makeatother
\fi

\DeclareMathOperator*{\argmin}{arg\,min}

\newcommand{\R}{\mathbb{R}}
\newcommand{\norm}[1]{\left\lVert#1\right\rVert}

\newcommand{\eg}{e.g.\@\xspace}
\newcommand{\ie}{i.e.\@\xspace}

\title{When World Models Stall: Execution-Conditioned Planning in Latent Space}

\ifhtml
\author{\htmlauthors}
\date{December 22, 2026}
\else
\author[1]{Chen Lin}
\author[1]{Hongwei Wang}
\author[2]{Yiyang Tu}
\author[3]{Jiacheng Zhou}
\author[4,*]{Shuangkang Fang}
\author[5,*]{Bin Li}

\affiliation[1]{Tongji University}
\affiliation[2]{Zhejiang University of Technology}
\affiliation[3]{Fudan University}
\affiliation[4]{Beihang University}
\affiliation[5]{Shenzhen Institutes of Advanced Technology}

\contribution[*]{Corresponding authors}

\abstract{Latent world models can plan directly from image goals, yet their objective remains Markovian and memoryless: it measures only the predicted distance to the goal and keeps no record of what the controller has already tried. When model mismatch, non-convex latent geometry, or multi-branch scale asymmetries prevent a plan from making progress, replanning from nearly the same state minimizes the same cost and reproduces the failed actions, trapping the active controller in a closed-loop limit cycle we call a \emph{STALL}. We propose \emph{Execution-Conditioned Planning} (ECP), a framework that turns an episode's own execution history into a corrective planning signal. ECP detects stalls by comparing recent latent movement with remaining goal distance. It remembers stalled states to discourage revisits without penalizing the goal, and temporarily increases the weight of unfinished proprioceptive goal components. Inspired by DART and ACT, we pair noisy, interaction-biased training data with sustained planning corrections at inference. ECP adds no learned parameters, acts entirely through the existing action optimizer, and applies to both frozen and online-adapted world models. On PushObj, success rises from 43.7\% to 72.3\% (+28.6 points) with a frozen ResNet world model, surpassing online-adapting AdaJEPA (69.4\%). With AdaJEPA, success reaches 77.7\%. On PushT, we achieve 63.7\% mean success across six visual shifts, 7.4 points above the strongest baseline. ECP improves Maze navigation without regressions and reduces Rope Chamfer distance by 30.2\% with DINO-WM.
}

\date{December 22, 2026}
\metadata[Project page]{\url{https://ecp-jepa.github.io/}}
\metadata[Code]{\url{https://github.com/Celveen/ECP-JEPA}}
\fi

\begin{document}

\maketitle
\ifhtml%
\begin{abstract}
Latent world models can plan directly from image goals, yet their objective remains Markovian and memoryless: it measures only the predicted distance to the goal and keeps no record of what the controller has already tried. When model mismatch, non-convex latent geometry, or multi-branch scale asymmetries prevent a plan from making progress, replanning from nearly the same state minimizes the same cost and reproduces the failed actions, trapping the active controller in a closed-loop limit cycle we call a \emph{STALL}. We propose \emph{Execution-Conditioned Planning} (ECP), a framework that turns an episode's own execution history into a corrective planning signal. ECP detects stalls by comparing recent latent movement with remaining goal distance. It remembers stalled states to discourage revisits without penalizing the goal, and temporarily increases the weight of unfinished proprioceptive goal components. Inspired by DART and ACT, we pair noisy, interaction-biased training data with sustained planning corrections at inference. ECP adds no learned parameters, acts entirely through the existing action optimizer, and applies to both frozen and online-adapted world models. On PushObj, success rises from 43.7\% to 72.3\% (+28.6 points) with a frozen ResNet world model, surpassing online-adapting AdaJEPA (69.4\%). With AdaJEPA, success reaches 77.7\%. On PushT, we achieve 63.7\% mean success across six visual shifts, 7.4 points above the strongest baseline. ECP improves Maze navigation without regressions and reduces Rope Chamfer distance by 30.2\% with DINO-WM.

\end{abstract}
\noindent\textbf{Project page:} \url{https://ecp-jepa.github.io/}\\
\textbf{Code:} \url{https://github.com/Celveen/ECP-JEPA}\par\fi

\begin{figure}[!h]
\centering
\ifhtml\includegraphics[width=1.4\linewidth]{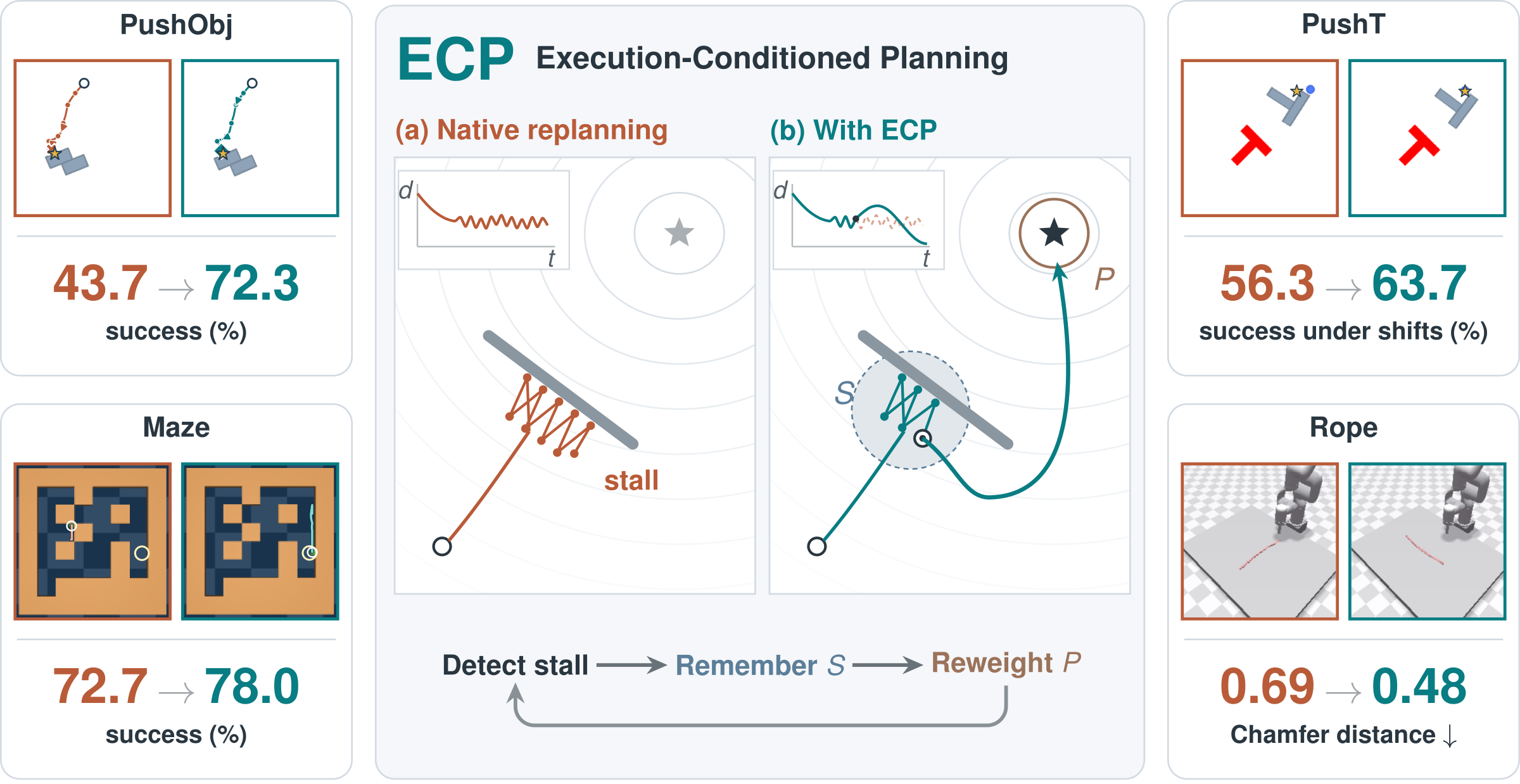}\else\includegraphics[width=\linewidth]{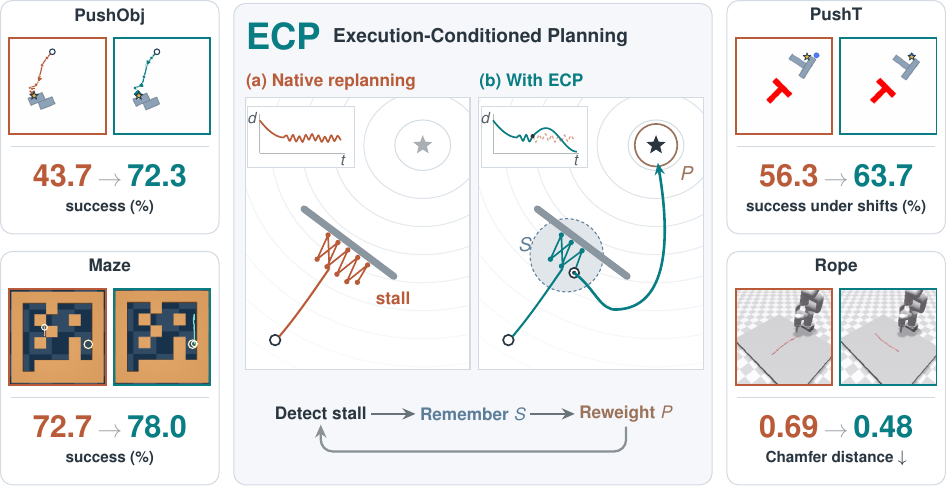}\fi{}
\caption{\textbf{Execution-Conditioned Planning (ECP) at a glance.}
Center: a native planner replans from nearly the same state, minimizes the same cost, and repeats the same actions, so its goal distance $d$ fluctuates without decreasing (a \emph{stall}).
ECP detects the stall, repels predictions from the stalled states (memory $S$), and temporarily reweights the unfinished goal terms ($P$); the agent first leaves the stalled region and then reaches the goal.
Sides: paired rollouts without (brown frame) and with ECP (teal frame) on four tasks, with the result before $\rightarrow$ after ECP below each pair.}
\label{fig:overview}
\end{figure}

\section{Introduction}
\label{sec:intro}

World models allow an agent to predict the consequences of its actions before taking them.
Joint-embedding predictive architectures (JEPAs) make such foresight practical for visual control by forecasting in a learned representation space rather than in pixels~\citep{assran2023ijepa,bardes2024vjepa}, and recent systems such as DINO-WM, V-JEPA~2, and LeWorldModel (LeWM) solve manipulation and navigation tasks specified only by a goal image, using receding-horizon model predictive control (MPC)~\citep{zhou2025dinowm,assran2025vjepa2,maes2026lewm}.

Despite their architectural differences, these planners share a structural limitation: their objective, the predicted latent distance to the goal, is \emph{Markovian and memoryless} across replans.
When model error, non-convex latent geometry, or an imbalance between visual and proprioceptive goal terms keeps an executed plan from making progress, the next planning call receives nearly the same observation, minimizes the same cost, and returns nearly the same actions.
We call this closed-loop failure a \emph{stall}.
A stalled controller is not idle: it keeps acting, but its trajectory cycles through configurations it has already visited until the execution budget runs out (\cref{fig:stall-cases}).
In manipulation, the pusher hovers beside an object that is nearly in place; in navigation, the agent paces the same corridor.
Existing remedies improve the predictor or the optimizer: they shape representation geometry~\citep{wang2026straightening,kang2026anisowm}, use stronger samplers~\citep{pinneri2021icem,williams2017mppi}, or adapt model parameters online~\citep{wang2026adajepa,mete2026optta}.
The objective they serve stays memoryless, and in our experiments stalls persist under online adaptation and deeper action search.

\begin{wrapfigure}{r}{0.47\textwidth}
\centering
\vspace{-1.2em}
\ifhtml\includegraphics[width=0.7\textwidth]{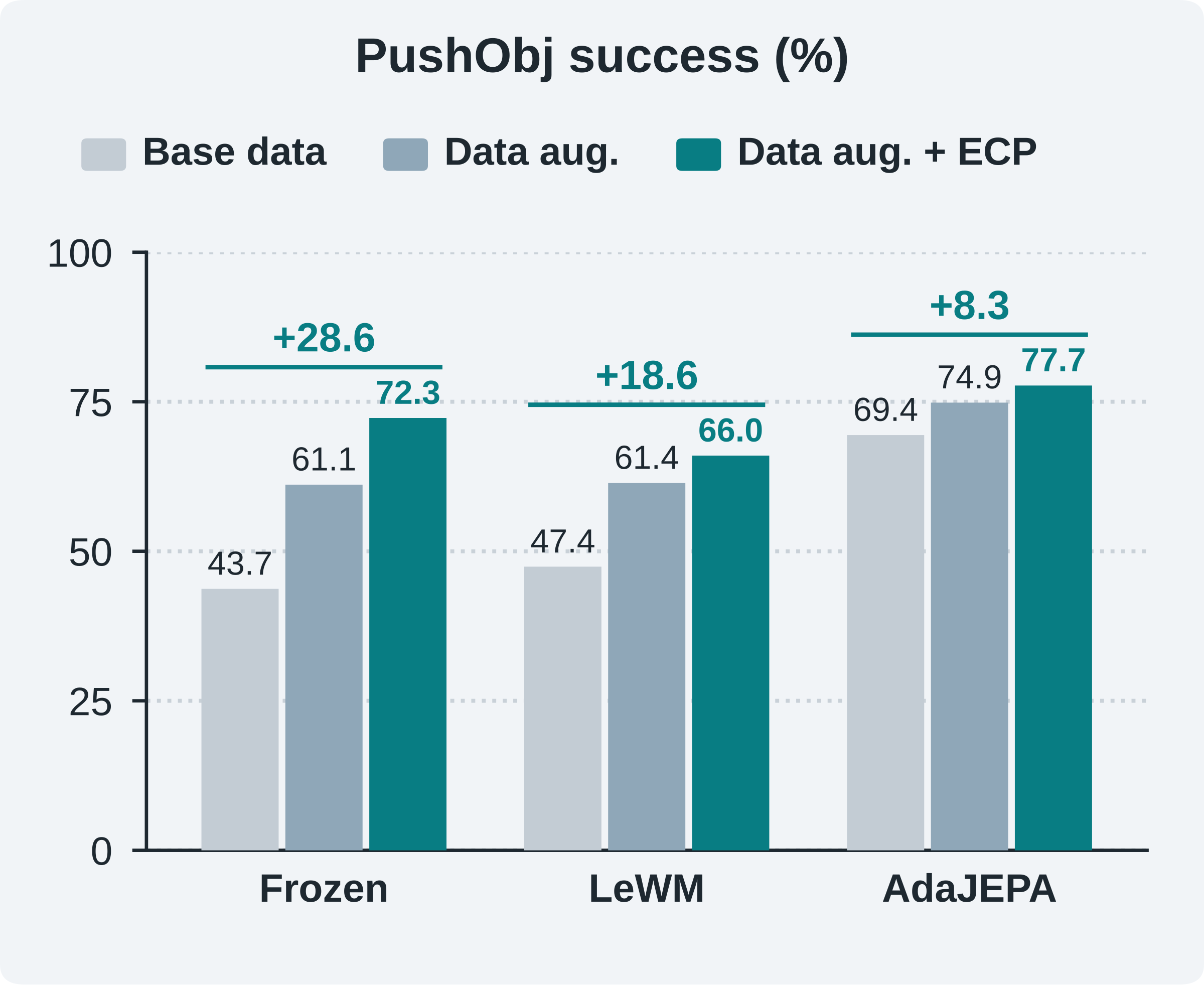}\else\includegraphics[width=\linewidth]{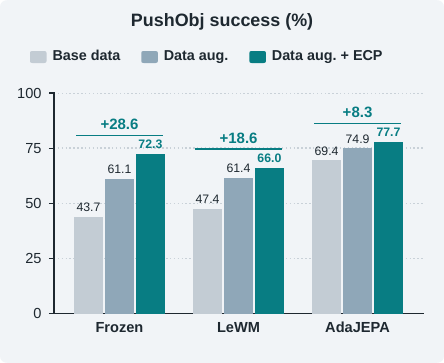}\fi{}
\caption{\textbf{Training data and ECP are complementary.} PushObj success (\%) of a ResNet world model with weights fixed (Frozen) or updated online (AdaJEPA), and of LeWM. Each group adds our interaction-biased data and then ECP to the base model (the released checkpoint, or LeWM trained on random actions); the line above each group gives the total gain.}
\label{fig:headline}
\vspace{-1em}
\end{wrapfigure}

Our starting point is that \emph{a stall is itself informative}.
Goal distance describes what remains to be done; the execution history shows where attempts to do it have failed.
A configuration to which the controller keeps returning marks a region where the current model, objective, and optimizer are jointly unproductive, and this evidence is available online, at test time, without supervision.

We propose \emph{Execution-Conditioned Planning} (ECP), which uses this evidence to reshape the next planning objective.
ECP detects stagnation by comparing net latent displacement over recent steps with the remaining goal distance, and then applies two corrections.
A \emph{stagnation memory} ($S$) places a smooth, compact-support repulsive cost around stalled observations and provably leaves the goal unpenalized.
A \emph{temporary goal reweighting} ($P$) amplifies the proprioceptive goal terms that the stalled plan left unfinished.
Both act through the existing action optimizer and add no learned parameters, so ECP applies to frozen and online-adapted world models alike.
Because stalls also depend on the data from which dynamics are learned, we pair ECP with a training recipe drawn from imitation learning: following DART~\citep{laskey2017dart} and AdaJEPA~\citep{wang2026adajepa}, we train on interaction-biased actions perturbed with Gaussian noise, which exposes the model to recovery states offline (\cref{fig:headline}).

To summarize, our contributions are:
\begin{itemize}[leftmargin=1.2em,itemsep=2pt,topsep=2pt]
\item \textit{Diagnosis:} We identify closed-loop \emph{stalling} as a failure mode shared by latent world-model planners, trace it to a Markovian goal objective without execution memory, and show that it persists under online adaptation and deeper action search.
\item \textit{Method:} We propose ECP, which detects stagnation from realized latent progress and reshapes the planning objective with a goal-preserving stagnation memory and a temporary subspace reweighting. It adds no learned parameters, leaves the world model unchanged, and is paired with interaction-biased training data that expose recovery states offline.
\item \textit{Results:} Together with interaction-biased training, ECP raises PushObj success of a frozen ResNet world model from 43.7\% to 72.3\%, above online-adapting AdaJEPA, and reaches 77.7\% with AdaJEPA. It also improves LeWM, Maze navigation, and DINO-WM on deformable Rope, and gives the best average under six PushT visual shifts. Ablations show why triggering matters: applying the same correction permanently, or searching deeper, breaks many native successes, whereas triggered ECP breaks none.
\end{itemize}

\section{Execution-Conditioned Planning}
\label{sec:method}

\begin{figure}[t]
\centering
\ifhtml\includegraphics[width=1.4\textwidth]{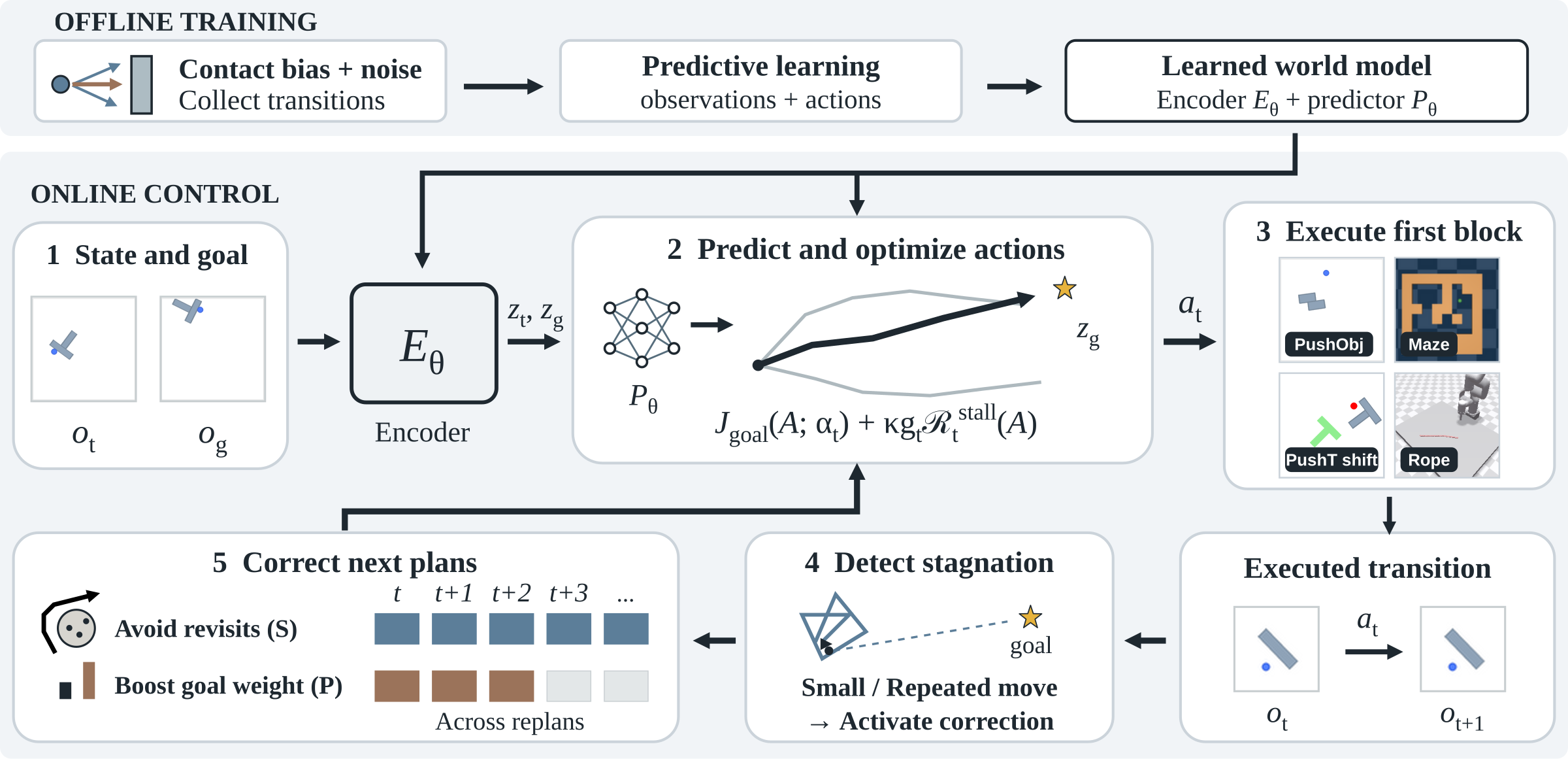}\else\includegraphics[width=\textwidth]{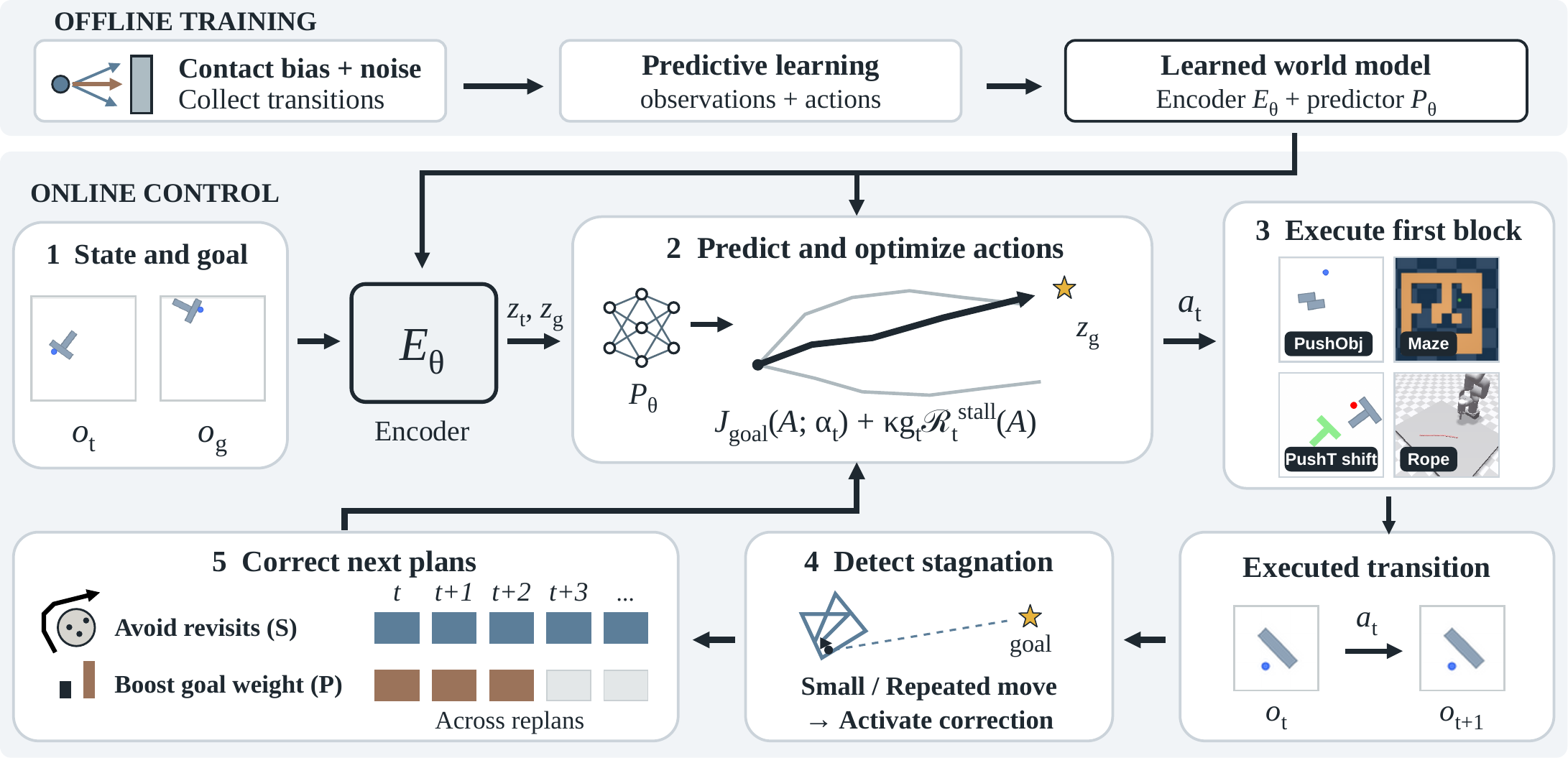}\fi{}
\caption{\textbf{Overview of ECP.}
Offline, the world model is trained on noisy, contact-biased actions.
Online, the planner encodes the current and goal images, optimizes actions through the world model, and executes the first block (1--3).
ECP flags a stall when net latent motion is small relative to the remaining goal distance (4), then penalizes revisits to stalled states through the memory $S$ (blue) and temporarily boosts the unfinished proprioceptive goal term through $P$ (brown) (5).}
\label{fig:method}
\end{figure}

ECP keeps the world model and the action optimizer of a latent planner and changes only the objective they optimize, which it conditions on what the controller has already executed (\cref{fig:method}).
We first review latent planning and show why it stalls (\cref{sec:prelim,sec:why-stall}), then describe ECP (\cref{sec:ecp}) and the training data we pair with it (\cref{sec:data}).

\subsection{Preliminaries: latent planning}
\label{sec:prelim}

At planning step $t$, the agent receives an observation $o_t=(x_t,p_t)$, consisting of an image $x_t$ and proprioception $p_t$, together with a goal observation $o_g$.
An encoder $E_\theta$ maps them to latent states $z_t=(z_t^v,z_t^p)$ and $z_g$, whose visual and proprioceptive branches have dimensions $d_v$ and $d_p$.
Given candidate action blocks $A=(a_1,\ldots,a_H)$ over horizon $H$, an action-conditioned predictor $P_\theta$ rolls out future states $\hat z_{t,h}(A)$, $h=1,\ldots,H$.
Model predictive control optimizes $A$, executes its first block, and replans from the resulting observation.
Planning quality is measured by a branch-normalized distance that balances visual and proprioceptive alignment,
\begin{equation}
 D_\alpha(z,z')=
 \frac{\norm{z^v-z'^v}^2}{d_v}
 +\alpha\frac{\norm{z^p-z'^p}^2}{d_p},
 \label{eq:metric}
\end{equation}
where $\norm{\cdot}$ is the Euclidean norm and $\alpha\geq0$ weights proprioception.
The planner's \emph{native} objective $J_{\rm goal}(A;\alpha)$ aggregates this distance to the goal, either at the terminal frame or across all horizon frames, depending on the planner.

\subsection{Why latent planners stall}
\label{sec:why-stall}

\begin{figure}[t]
\centering
\ifhtml\includegraphics[width=1.4\textwidth]{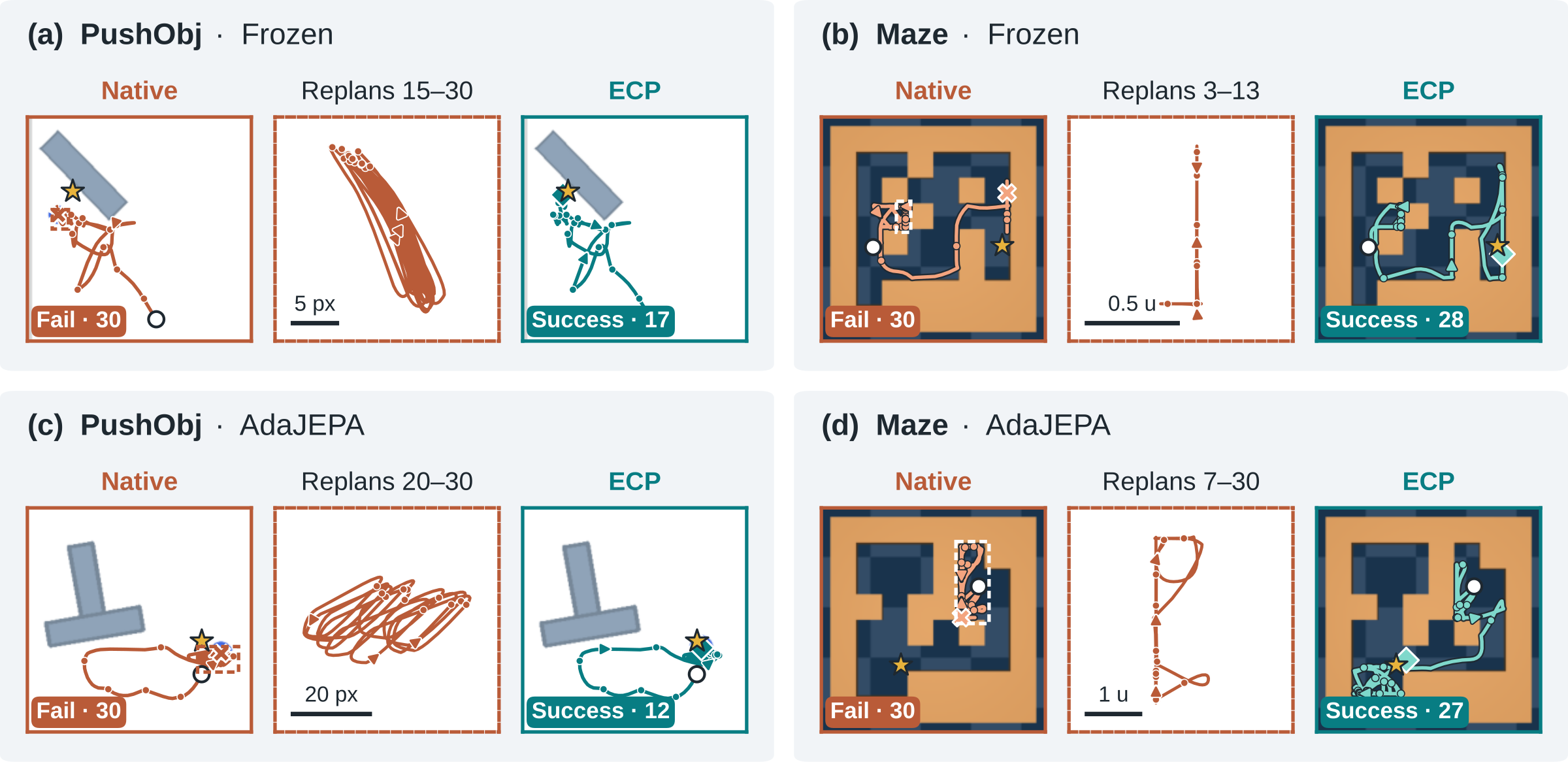}\else\includegraphics[width=\textwidth]{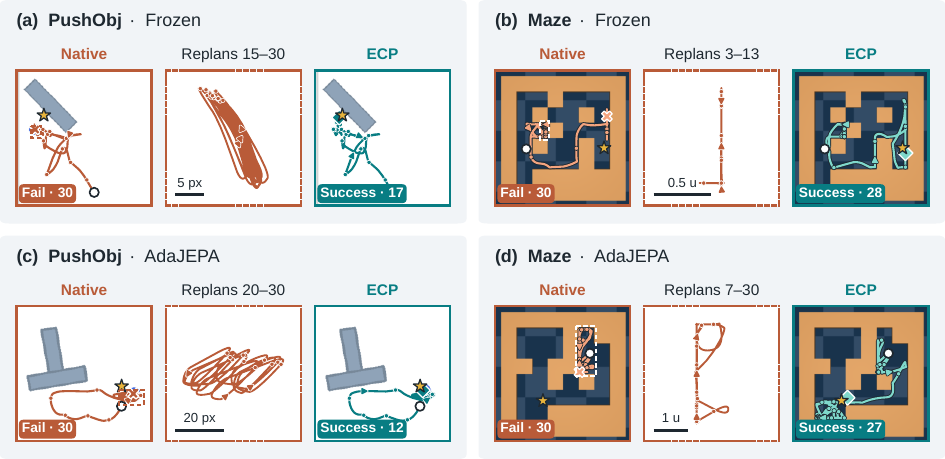}\fi{}
\caption{\textbf{Native planners stall; ECP recovers.}
Four PushObj and Maze episodes with the same start and goal for both planners.
The native planner (left) keeps revisiting the same configurations during the dashed interval, enlarged in the middle with a scale bar, and exhausts its 30-replan budget; ECP (right) leaves that region and succeeds.
Badges give the outcome and the replans used; circles, stars, crosses, and diamonds mark starts, goals, failures, and successes.}
\label{fig:stall-cases}
\end{figure}

The native objective depends only on the current observation and the goal, so it keeps no record of execution.
If a plan fails to make progress ($z_{t+1}\approx z_t$), the next call optimizes nearly the same cost and can repeat the failed attempt, even while the model adapts.
\Cref{fig:stall-cases} shows four such episodes.
With fixed and online-adapted ResNet world models alike, the native planner keeps moving, but over many consecutive replans (dashed boxes) its trajectory stays within a small region: the pusher circles near the object in PushObj, and the agent moves back and forth in one corridor in Maze.
Net progress over these replans is close to zero, and the episode ends at the replan budget.
Two observations follow.
First, the stalled configuration is recognizable online from the agent's own latent trajectory: net displacement becomes small relative to the remaining goal distance.
Second, the remaining error is often concentrated in one part of the goal: in PushObj, the object is nearly aligned ($z_t^v\approx z_g^v$) while the pusher position is still open ($z_t^p\neq z_g^p$).
ECP turns each observation into a correction.

\subsection{The ECP objective}
\label{sec:ecp}

ECP conditions the planning objective on the episode's execution history:
\begin{equation}
 A_t^*=\argmin_A\left\{
 J_{\rm goal}(A;\alpha_t)
 +\kappa g_t\mathcal R_t^{\rm stall}(A)\right\}.
 \label{eq:objective}
\end{equation}
Here $\mathcal R_t^{\rm stall}$ penalizes predicted states near stalls stored in an episode memory $\mathcal M_t$, $\kappa$ sets its strength, the gate $g_t\in\{0,1\}$ switches it on, and $\alpha_t$ is the proprioceptive weight, which can be raised temporarily above its base value $\alpha_0$.
Before the first detected stall, $\mathcal M_t=\emptyset$ and $\alpha_t=\alpha_0$, so ECP plans exactly like the native controller.
The encoder, predictor, and optimizer are untouched, and $\theta$ may stay fixed or be updated online.

\paragraph{Detecting stagnation.}
\label{sec:trigger}
A stalled controller can execute large, oscillating actions and still end where it began, so ECP measures \emph{net} progress rather than motion.
It compares the latent displacement over the last $W$ feedback steps with the remaining distance to the goal and maps the ratio to a stall weight:
\begin{equation}
 r_t=\sqrt{\frac{D_{\alpha_0}(z_t,z_{t-W})}
 {\max\{D_{\alpha_0}(z_t,z_g),\epsilon\}}},
 \qquad
 w_t=\operatorname{clip}_{[0,1]}\!\left(
 \frac{\gamma_{\rm hi}-r_t}{\gamma_{\rm hi}-\gamma_{\rm lo}}\right),
 \label{eq:rate}
\end{equation}
where $\epsilon$ is a small numerical floor.
The weight $w_t$ is one when net progress is small relative to the remaining distance ($r_t\leq\gamma_{\rm lo}$) and falls linearly to zero at $\gamma_{\rm hi}$; because $r_t$ is a ratio, it does not depend on the scale of the latent space.
Whenever $w_t>0$, the observation and its weight are added to $\mathcal M_t$.
All observations, past and present, are encoded with the current encoder, so detection stays consistent while the model adapts.

\paragraph{Stagnation memory ($S$).}
\label{sec:memory}
The memory turns detected stalls into a repulsive cost around the stalled states.
Before each planning call, every stored observation is encoded as a memory state $m_j$ with weight $w_j$, and its goal distance $d_j=D_{\alpha_0}(m_j,z_g)$ sets both its amplitude $s_j=d_j/(H+1)$ and its squared radius $\rho_j=\beta d_j$, with $\beta<1$.
A compact-support hinge $K_j$ penalizes predicted states near each memory, and the regularizer sums these penalties over memories and horizon frames:
\begin{equation}
 K_j(z)=\left[1-\frac{D_{\alpha_0}(z,m_j)}{\rho_j}\right]_+^2,
 \qquad
 \mathcal R_t^{\rm stall}(A)
 =\sum_{h=1}^{H}\pi_h
 \sum_{j\in\mathcal M_t}w_js_jK_j(\hat z_{t,h}(A)),
 \label{eq:kernel}
\end{equation}
where $[u]_+=\max(u,0)$, and weights $\pi_h\propto2^h$ emphasize later frames to favor plans that leave the stalled region.
Memories persist for the rest of the episode.
Scaling each memory with its goal distance gives two properties, proved in \cref{sec:properties}.
First, \emph{goal exclusion}: since $\beta<1$, no kernel reaches the goal, so the memory never penalizes the target.
Second, \emph{$C^1$ local repulsion}: the penalty and its gradient vanish outside each neighborhood, so plans that avoid stalled regions are optimized exactly as before.

\paragraph{Temporary goal reweighting ($P$).}
\label{sec:weighting}
Memory tells the planner \emph{where not to return}, but not \emph{what to finish}.
When a stall is detected, ECP multiplies the proprioceptive weight by $b>1$ for the next three planning calls; a new stall renews the boost, and $\alpha_t$ otherwise returns to $\alpha_0$.
The native objective therefore still drives normal progress, and the extra weight acts only while a stalled residual remains.

\paragraph{Coordinating with online adaptation.}
\label{sec:gate}
By default, $g_t=1$ and ECP acts from the first stall.
When the world model adapts online, however, an early stall may still resolve through learning.
An optional loss gate therefore delays correction until learning stops helping: it tracks the relative decrease of the one-step prediction loss over the last few replans and opens, for the rest of the episode, at the first stall at which this decrease falls below a threshold $\tau_g$ (\cref{sec:planning-details}).
Stalls observed before the gate opens are still stored, so the first corrective plan can use them.

\subsection{Interaction-biased training data}
\label{sec:data}

While ECP corrects stalls online, the training data decide whether the world model has seen recovery interactions at all.
Following DART~\citep{laskey2017dart} and AdaJEPA's contact-biased collection~\citep{wang2026adajepa}, we perturb each source action with a small bias toward the object and with Gaussian noise, and keep only trajectories that make contact.
The training objective, Temporal Straightening~\citep{wang2026straightening}, is unchanged; \cref{sec:training-details} gives the perturbation and the dataset.

\section{Experimental Setup}
\label{sec:setup}

We evaluate ECP on four task families that differ in dynamics, world model, and optimizer (\cref{tab:suite}).
\emph{PushObj} pushes objects of seven shapes into goal poses, three of them unseen in training.
\emph{PushT} repeats the pushing task under six visual shifts of the observations to test robustness.
\emph{Maze} is navigation in held-out layouts, and \emph{Rope} manipulates a deformable rope into a target shape.

\begin{table}[t]
\centering
\caption{\textbf{Evaluation suite.} Every task is specified by a goal image. Budget counts executed controls (pushes on Rope); success requires the position and object-angle errors (PushObj, PushT), the goal distance (Maze), or the Chamfer distance (Rope) to fall below the listed tolerance. GD: gradient descent; CEM: cross-entropy method.}
\label{tab:suite}
\small
\setlength{\tabcolsep}{4.5pt}
\begin{tabular}{@{}lllllll@{}}
\toprule
Task & Episodes & World models & Optimizer & Budget & Success & ECP\\
\midrule
PushObj & 350 tasks, 7 shapes & ResNet, DINO-WM, LeWM & GD, CEM & 150 & 20~px, $\pi/9$ & $S{+}P$\\
PushT & 50 pairs, 7 conditions & ResNet, DINO-WM, LeWM & GD, CEM & 150 & 20~px, $\pi/9$ & $S{+}P$\\
Maze & 100 tasks, 5 layouts & ResNet & GD & 150 & 0.5 units & $S$\\
Rope & 20 targets, 3 seeds & DINO-WM & CEM & 20 & CD $0.3$ & $S$\\
\bottomrule
\end{tabular}
\end{table}

\paragraph{World models.}
Our main world model couples a ResNet visual encoder with a latent Transformer predictor trained offline.
\emph{Frozen} keeps all weights fixed during execution, whereas \emph{AdaJEPA} adapts them online from executed transitions~\citep{wang2026adajepa}.
\emph{Released} denotes the published checkpoint and \emph{Data aug.}\ a checkpoint trained on our interaction-biased data (\cref{sec:data}).
DINO-WM~\citep{zhou2025dinowm} and LeWM~\citep{maes2026lewm} keep fixed weights.

\paragraph{Baselines.}
\emph{Native} denotes each planner without ECP.
We compare complete controllers with released DINO-WM and LeWM, each planned with GD and CEM, and with released AdaJEPA; on PushT, we also compare fixed R3M, DINOv2, and DDP-WM representations.
\emph{Ours} adds interaction-biased training and ECP on PushObj and PushT, and ECP alone to the released models on Maze and Rope.

\paragraph{Protocol.}
Runs with and without ECP share task instances, checkpoints, seeds, and budgets, so they are identical until ECP first intervenes, and any difference in outcome is caused by the correction.
Besides success, we therefore count \emph{rescues}, native failures that ECP solves, and \emph{harms}, native successes that it loses.
DINO-WM and LeWM baselines use a separate PushObj task list with the same shapes, and \cref{sec:implementation} lists all hyperparameters.

\section{Results}
\label{sec:results}

We compare complete controllers with recent world models (\cref{sec:comparison}), apply ECP across backbones and tasks (\cref{sec:generality}), analyze its design (\cref{sec:analysis}), and examine executions after a stall (\cref{sec:qualitative}).

\subsection{Comparison with recent world models}
\label{sec:comparison}

\begin{table*}[t]
\centering
\caption{\textbf{Comparison with recent world models.}
Success (\%) on the seven PushObj shapes (left) and on PushT under clean observations and six visual shifts (right).
Ours adds interaction-biased training and ECP to the released Frozen and AdaJEPA models.
Opt.\ is the action optimizer (gradient descent or CEM), Avg.\ excludes Clean, and bold marks the best result in each column.
Sq., sT: square and small-T shapes; S\&P: salt-and-pepper noise; Agent, Object, Goal: that element is recolored red.}
\label{tab:main}
\small
\setlength{\tabcolsep}{2.4pt}
\begin{adjustbox}{max width=\textwidth}
\begin{tabular}{@{}ll*{16}{r}@{}}
\toprule
& &\multicolumn{8}{c}{PushObj}&\multicolumn{8}{c}{PushT}\\
\cmidrule(lr){3-10}\cmidrule(lr){11-18}
Method & Opt. & I & L & Sq. & Z & sT & $+$ & T & Avg. & Clean & Blur & S\&P & Dark & Agent & Object & Goal & Avg.\\
\midrule
DINO-WM~\citep{zhou2025dinowm} & GD & 18 & 72 & 30 & 46 & 60 & 56 & 62 & 49.1 & 50 & 44 & 8 & 50 & 44 & \textbf{36} & 46 & 38.0\\
DINO-WM~\citep{zhou2025dinowm} & CEM & 32 & 82 & 34 & 62 & 72 & 78 & 74 & 62.0 & 48 & 40 & 2 & 44 & 40 & 24 & \textbf{48} & 33.0\\
LeWM~\citep{maes2026lewm} & GD & 18 & 80 & 40 & 74 & 72 & 68 & 72 & 60.6 & 64 & 62 & 62 & 58 & 4 & 16 & 34 & 39.3\\
LeWM~\citep{maes2026lewm} & CEM & 28 & 80 & 46 & 72 & \textbf{76} & 72 & 74 & 64.0 & 72 & 66 & 64 & 64 & 2 & 20 & 26 & 40.3\\
Frozen (released) & GD & 24 & 56 & 28 & 40 & 48 & 54 & 56 & 43.7 & 60 & 50 & 60 & 52 & 56 & 10 & 36 & 44.0\\
AdaJEPA (released) & GD & 40 & \textbf{92} & 40 & 78 & 70 & 84 & 82 & 69.4 & 82 & 76 & 76 & 76 & 60 & 10 & 40 & 56.3\\
\midrule
\textbf{Ours (frozen)} & GD & 46 & 84 & 46 & 92 & 62 & \textbf{88} & 88 & 72.3 & 82 & 72 & 70 & 78 & \textbf{68} & 12 & 34 & 55.7\\
\textbf{Ours (AdaJEPA)} & GD & \textbf{54} & \textbf{92} & \textbf{50} & \textbf{98} & 72 & \textbf{88} & \textbf{90} & \textbf{77.7} & \textbf{86} & \textbf{86} & \textbf{80} & \textbf{88} & \textbf{68} & 18 & 42 & \textbf{63.7}\\
\bottomrule
\end{tabular}
\end{adjustbox}
\end{table*}

\Cref{tab:main} compares complete controllers on PushObj and under the six PushT visual shifts.
\emph{Ours (AdaJEPA)} has the best average on both benchmarks, 77.7\% on PushObj and 63.7\% on PushT, which is 8.3 and 7.4 points above the strongest baseline, and it leads in 13 of the 16 columns.
\emph{Ours (frozen)} surpasses released AdaJEPA on PushObj without updating a single weight.
Fixed pretrained representations (R3M, DINOv2, DDP-WM) stay below both of our controllers on PushT (\cref{tab:extra-baselines}), and adding ECP never lowers success in any of the 28 combinations of checkpoint, update rule, and visual shift (\cref{tab:pusht-ecp}).

\subsection{Generality across backbones, tasks, and updates}
\label{sec:generality}

\begin{table}[t]
\centering
\begin{minipage}[b]{\sidewidth{0.52}}
\centering
\captionof{table}{\textbf{ECP components on PushObj.} Success (\%) of the ResNet world model from the released checkpoint or trained on interaction-biased data (Data aug.). $S$ adds the stagnation memory and $P$ the temporary goal reweighting. Each component helps in every setting.}
\label{tab:components}
\small
\setlength{\tabcolsep}{4pt}
\begin{tabular}{@{}llrrrr@{}}
\toprule
Checkpoint & Updates & Native & $S$ & $P$ & $S{+}P$\\
\midrule
Released & Frozen &43.7&44.9&\textbf{60.0}&59.7\\
Released & AdaJEPA &69.4&71.4&72.9&\textbf{73.1}\\
Data aug. & Frozen &61.1&62.6&\textbf{72.3}&\textbf{72.3}\\
Data aug. & AdaJEPA &74.9&76.0&\textbf{77.1}&76.9\\
\bottomrule
\end{tabular}
\end{minipage}\hfill
\begin{minipage}[b]{\sidewidth{0.44}}
\centering
\captionof{table}{\textbf{ECP on other backbones and tasks.} Success (\%) without and with ECP. Weights stay fixed except for AdaJEPA. ECP uses $S$ on Maze and Rope and a contact-directed $P$ on LeWM.}
\label{tab:generality}
\small
\setlength{\tabcolsep}{4pt}
\begin{tabular}{@{}llrr@{}}
\toprule
Task & World model & Native & ECP\\
\midrule
PushObj & LeWM &61.4&\textbf{66.0}\\
Maze & ResNet (Frozen) &48.0&\textbf{50.0}\\
Maze & ResNet (AdaJEPA) &63.0&\textbf{66.0}\\
Rope & DINO-WM (CEM) &55.0&\textbf{71.7}\\
\bottomrule
\end{tabular}
\end{minipage}
\end{table}

\paragraph{Checkpoints and update rules.}
\Cref{tab:components} adds each correction to the ResNet world model under both checkpoints and both update rules.
The gain is largest where the native planner is weakest: 16.0 points for the released frozen model, against 3.7 points once AdaJEPA already adapts online.
Reweighting contributes most on PushObj, where stalls typically leave the object nearly aligned and the pusher off target, which is exactly the residual that $P$ is designed to finish.

\begin{figure}[t]
\centering
\ifhtml\includegraphics[width=1.4\textwidth]{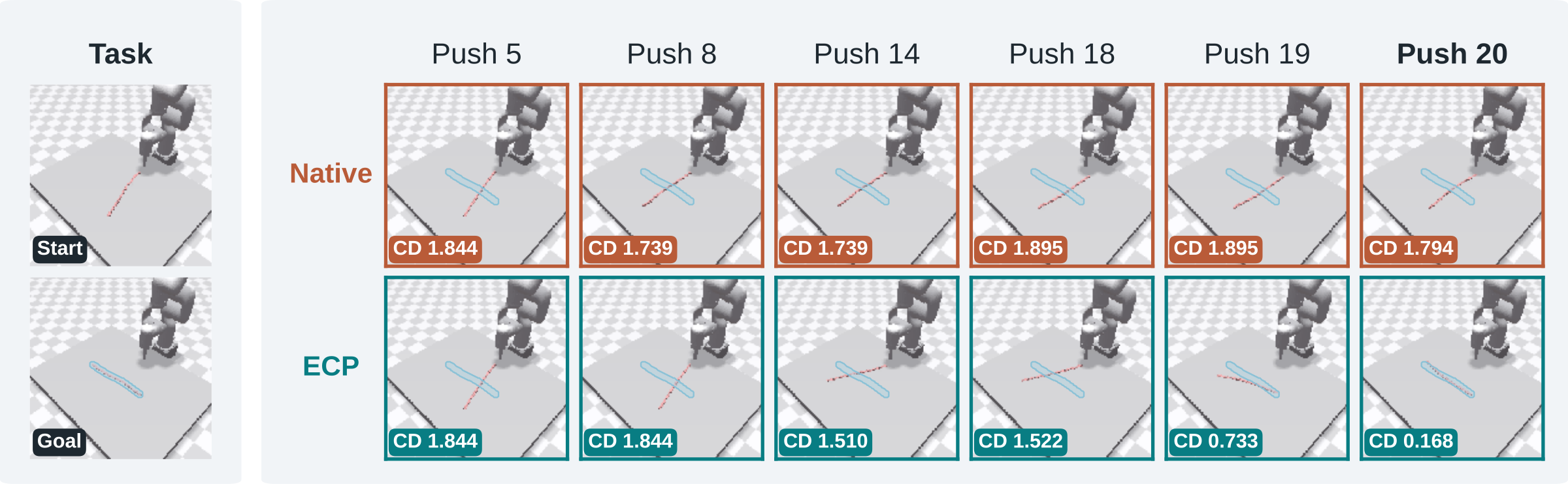}\else\includegraphics[width=\textwidth]{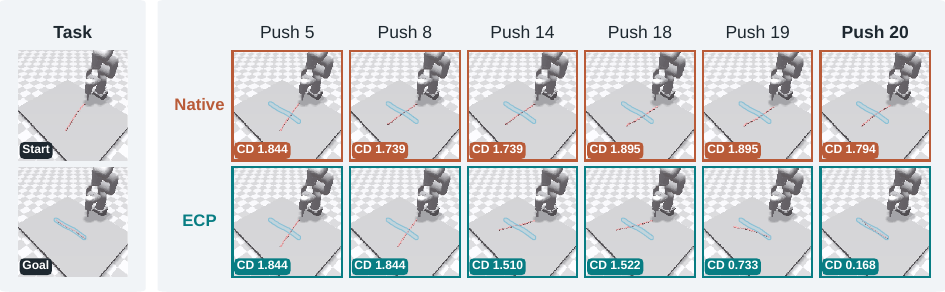}\fi{}
\caption{\textbf{Rope recovery.} Native DINO-WM (top) and with ECP (bottom) from the same start toward the same goal rope (pale blue), shown at matching push counts; badges give the Chamfer distance (CD) to the goal. Only ECP reaches the success threshold of $\text{CD}<0.3$, by push 20.}
\label{fig:rope-main-rollout}
\end{figure}

\paragraph{Other backbones and tasks.}
\Cref{tab:generality} applies ECP to other world models and tasks.
LeWM has no separate proprioceptive branch, so $P$ becomes a temporary contact-directed term on the predicted pusher positions (\cref{sec:backbone}); optimized through the world model, it outperforms prescribing pusher offsets directly.
On Maze, stalls come from pacing a corridor rather than from an unfinished goal component, and memory alone matches the best AdaJEPA result without losing a native success (\cref{tab:maze-controls}).
Rope changes the backbone, the optimizer, and the object at once; there, ECP also lowers the final Chamfer distance by 30.2\% and uses fewer pushes (\cref{fig:rope-main-rollout,fig:rope-cd}).

\paragraph{Training data and ECP are complementary.}
Interaction-biased data and ECP address different causes of a stall: the first lets the model see recovery interactions during training, the second stops the planner from repeating a failed attempt.
Their gains add up on every model in \cref{fig:headline}.
The data alone also double the PushObj success of DINO-WM with CEM, from 24.6\% to 48.9\% (\cref{tab:dinowm-aug}), far beyond the spread across independently trained checkpoints (\cref{tab:training}).

\subsection{Ablations and analysis}
\label{sec:analysis}

\begin{figure}[t]
\centering
\ifhtml\includegraphics[width=1.4\textwidth]{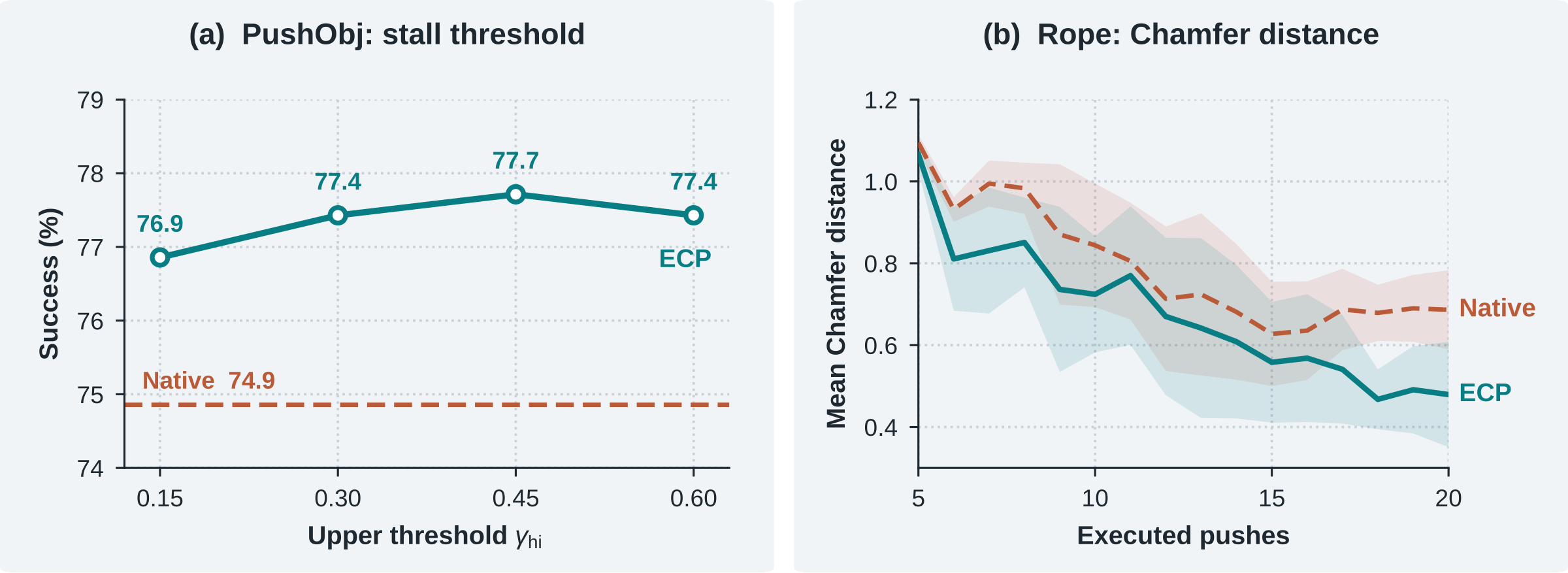}\else\includegraphics[width=\textwidth]{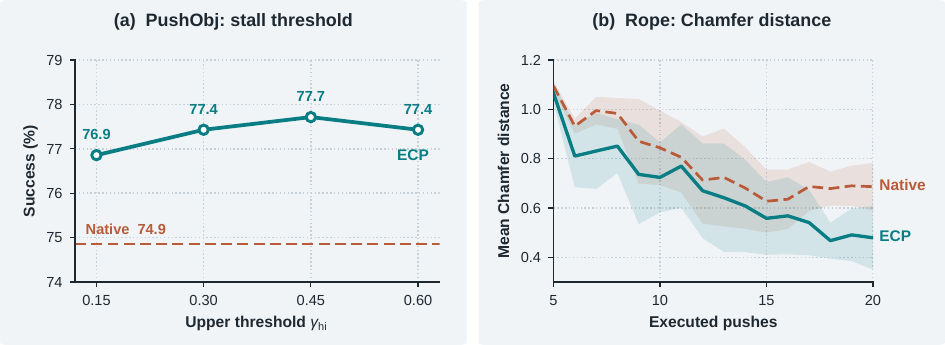}\fi{}
\ifhtml\else
\begin{subfigure}{0pt}\phantomsubcaption\label{fig:threshold}\end{subfigure}%
\begin{subfigure}{0pt}\phantomsubcaption\label{fig:rope-cd}\end{subfigure}%
\fi
\caption{\textbf{Threshold sensitivity and Rope error.}
(a)~PushObj success of ECP as the stall threshold $\gamma_{\rm hi}$ varies fourfold, with AdaJEPA; the dashed line is native planning. Success stays within 76.9--77.7\%.
(b)~Mean Chamfer distance on Rope without and with ECP, from push 5, after which ECP can act; bands show the spread over seeds. ECP lowers the error sooner and ends lower.}
\label{fig:threshold-rope}
\ifhtml\label{fig:threshold}\label{fig:rope-cd}\fi
\end{figure}

\paragraph{ECP is robust to the stall threshold.}
\Cref{fig:threshold} varies $\gamma_{\rm hi}$ over a fourfold range.
Larger thresholds trigger earlier and in more episodes, yet success stays within 76.9--77.7\% and always above native planning, so the threshold needs no careful tuning.

\paragraph{Memory works best in the joint latent.}
Memory is most effective on the joint visual--proprioceptive latent, which separates scenes that share an agent position, and it outperforms proprioception-only memory at every tested strength (\cref{tab:memory-strength}).
Applying the correction in action space also helps, but it needs the physical pusher state (\cref{tab:action}).

\begin{table}[t]
\centering
\begin{minipage}[b]{\sidewidth{0.55}}
\centering
\captionof{table}{\textbf{Conditional versus permanent correction.} PushObj success of the frozen ResNet model trained on interaction-biased data. Permanent weighting keeps the $10\times$ goal weight for the whole episode, and lookahead searches extra action prefixes. Rescue/harm count native failures solved and native successes lost.}
\label{tab:timing}
\small
\setlength{\tabcolsep}{4pt}
\begin{tabular}{@{}lrr@{}}
\toprule
Planning variant & Success (\%) & Rescue / harm\\
\midrule
Native MPC &61.1&---\\
Permanent weighting &66.3&50 / 32\\
Lookahead search &63.1&34 / 27\\
ECP + triggered lookahead &69.4&29 / 0\\
ECP (triggered $S{+}P$) &\textbf{72.3}&39 / 0\\
\bottomrule
\end{tabular}
\end{minipage}\hfill
\begin{minipage}[b]{\sidewidth{0.41}}
\centering
\captionof{table}{\textbf{Cost of ECP.} The same PushObj controller without and with ECP on one RTX 3090. Task time counts failed tasks at the full budget, and memory is the peak allocated by PyTorch.}
\label{tab:cost-main}
\small
\setlength{\tabcolsep}{4pt}
\begin{tabular}{@{}lrr@{}}
\toprule
 & Native & ECP\\
\midrule
Success (\%) &61.1&\textbf{72.3}\\
Planning (ms / replan) &747.2&768.3\\
Replans / task &15.59&13.66\\
Task time (s) &15.25&\textbf{13.41}\\
Peak memory (GB) &0.88&1.04\\
\bottomrule
\end{tabular}
\end{minipage}
\end{table}

\paragraph{When to correct matters more than how hard to search.}
\Cref{tab:timing} applies the same reweighting permanently or replaces ECP with deeper search.
Permanent reweighting rescues more failures than ECP but breaks 32 native successes, and lookahead search breaks 27 for a small net gain.
Triggered ECP breaks none.
Correcting only after a stall leaves episodes that are still making progress untouched, which is why it ends with the highest success.

\paragraph{Online adaptation needs a gate.}
With AdaJEPA on Maze, correcting at the first stall rescues failures but also loses native successes, and simply freezing the model at a stall loses many more (\cref{tab:maze-controls,tab:maze-full}).
The loss gate (\cref{sec:gate}) waits until learning stops helping; it keeps every native success at 30 replans and reaches 87\% success within 50.

\paragraph{ECP is cheap.}
ECP adds 2.8\% planning time per replan, but rescued episodes no longer run to the full budget, so tasks finish 12.1\% faster on average (\cref{tab:cost-main}).

\subsection{Qualitative analysis}
\label{sec:qualitative}

\begin{figure}[t]
\centering
\ifhtml\includegraphics[width=1.4\textwidth]{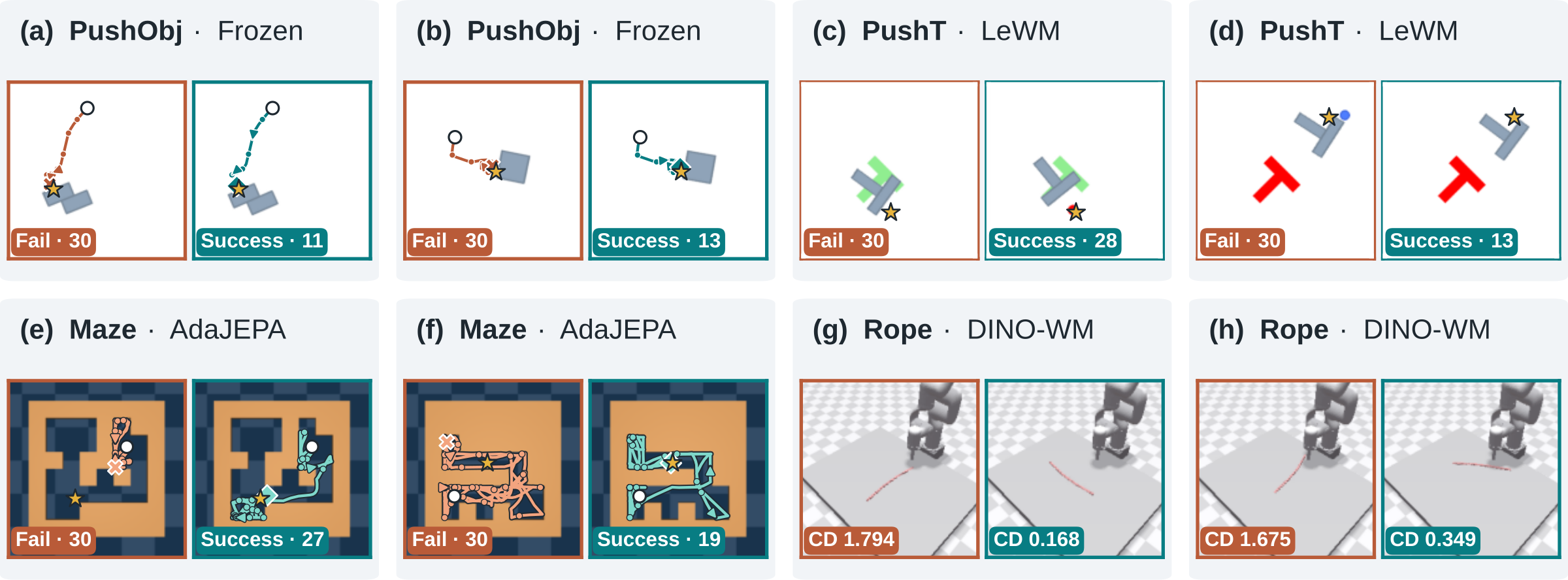}\else\includegraphics[width=\textwidth]{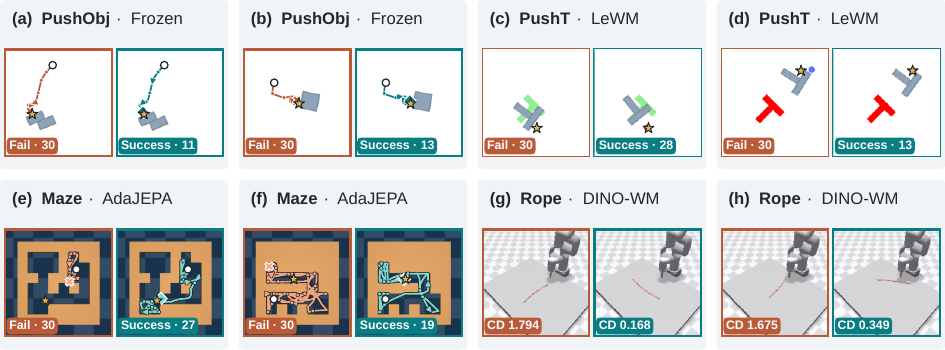}\fi{}
\caption{\textbf{Paired recoveries across tasks.} Each panel compares runs without (brown) and with (teal) ECP from the same start; titles give the task and world model. Badges give each run's outcome and final replan, or its final Chamfer distance (CD) on Rope. ECP succeeds in (a--g); in (h), it lowers CD although both runs fail.}
\label{fig:execution-recovery}
\end{figure}

In \cref{fig:stall-cases}a, the native frozen planner nearly aligns the object by replan 15 and then circles without closing the pusher error; ECP shares those first 15 plans and succeeds two replans later (\cref{fig:push-distance}).
The episode is typical: within three replans of a trigger, ECP moves the pusher away from the stalled position in 38\% of episodes, against 11\% for native planning, and within ten replans it reduces the object error or succeeds in 34\%, against 1\% (\cref{sec:behavior}).
\Cref{fig:execution-recovery} shows such recoveries on all four task families; on Maze, for example, memory sends the agent out of the corridor it was pacing.

\subsection{Limitations}
\label{sec:limitations}

\paragraph{Dependence on the representation.}
ECP corrects the objective, but it plans in the model's latent space and cannot recover information that the representation does not encode.
Under red-object recoloring on PushT, all ResNet controllers remain weak (\cref{tab:pusht-ecp}).

\paragraph{Proprioceptive structure.}
$P$ assumes a latent that separates proprioceptive from visual goal terms.
LeWM lacks this separation, and there $P$ needs a task-specific contact term (\cref{sec:backbone}).

\paragraph{Evaluation scope.}
The overlap between the released pretraining data and the evaluation targets is not documented; source-disjoint tasks with more training seeds would test transfer more strictly~\citep{agarwal2021statistical,henderson2018matters}.

\section{Related Work}
\label{sec:related}
\paragraph{World models and latent planning.}
Planning through a learned model dates back to Dyna and neural MPC~\citep{sutton1991dyna,nagabandi2018neural,chua2018pets}. Visual control moved from locally linear embeddings and pixel prediction~\citep{watter2015embed,finn2017foresight} to the learned latent state spaces of World Models, PlaNet, Dreamer, and TD-MPC2~\citep{ha2018worldmodels,hafner2019planet,hafner2020dreamer,hansen2024tdmpc2}, and joint-embedding predictive architectures (JEPAs) now predict representations directly~\citep{assran2023ijepa,bardes2024vjepa,balestriero2025lejepa}; DINO-WM, V-JEPA~2, and LeWorldModel plan from goal images with such predictors~\citep{zhou2025dinowm,assran2025vjepa2,maes2026lewm}, and SE-JEPA studies self-evolving latent world models~\citep{lin2026se}. ECP takes the world model as given and decides, from realized execution, when and how the planning objective should change.

\paragraph{Shaping representations and offline data.}
Another line of work improves the metric space or the training data before deployment. Representations can preserve rewards, transitions, or gradient planning paths~\citep{gelada2019deepmdp,farahmand2017valueaware,srinivas2018upn}; building on perceptual straightening~\citep{henaff2019straightening}, Temporal Straightening aligns consecutive latent displacements~\citep{wang2026straightening}, AnisoWM shapes directional metrics, and D-JEPA learns decision-aligned relations~\citep{kang2026anisowm,liu2026djepa}. On the data side, pushing depends on contact configurations, and active poking yields informative transitions~\citep{lynch1996pushing,agrawal2016poking,yu2016pushing}; DAgger relabels learner-visited states with an expert~\citep{ross2011dagger}, and DART injects action noise to expose recovery states~\citep{laskey2017dart}. Our training data follow DART and AdaJEPA's contact-biased collection~\citep{wang2026adajepa} without expert labels (\cref{sec:data}). All of these act before deployment; ECP adds an online cost specific to the current episode.

\paragraph{Search and adaptation at test time.}
MPC re-optimizes actions as observations arrive~\citep{garcia1989mpc}, with samplers such as CEM, iCEM, and MPPI~\citep{rubinstein1999cem,pinneri2021icem,williams2017mppi}. Test-time training and entropy minimization update parameters under distribution shift~\citep{sun2020ttt,wang2021tent}; in control, AdaJEPA adapts world-model weights from executed transitions, and OpTTA adds an optimistic goal-reaching cost during adaptation~\citep{wang2026adajepa,mete2026optta}. ECP changes the objective instead, and when the model adapts online, it times its intervention by the prediction loss.

\paragraph{Memory and temporal structure in control.}
Steering away from visited traps is a classic idea. Potential fields shape local motion but suffer from local minima and can block a goal that lies near an obstacle~\citep{khatib1986potential,koren1991potential}, Tabu Search uses memory to discourage revisits~\citep{glover1989tabu}, and SoRB turns stored observations into waypoints~\citep{eysenbach2019sorb}. Behavior and skill priors bias control with prior experience~\citep{tirumala2022behaviorpriors,pertsch2021spirl}, and ACT executes action chunks to reduce compounding errors~\citep{zhao2023act}. ECP's memory is built online only from states where the current execution stalled, scales its radius with goal distance so that the goal is never penalized, and needs no demonstrations or learned priors.

\section{Conclusion}
\label{sec:conclusion}

We identified \emph{stalling} as a closed-loop failure mode of latent world-model planners that arises from optimizing a Markovian goal objective with no memory of execution.
\emph{Execution-Conditioned Planning} (ECP) turns the episode's execution history into a corrective signal: it detects stagnation from realized latent progress, steers predictions away from stalled states with a goal-preserving memory, and temporarily reweights unfinished goal terms.
ECP needs no learned parameters and works with frozen and online-adapted models; combined with interaction-biased training, it improves manipulation, robustness to visual shifts, navigation, and deformable-object control.
These results suggest that execution history belongs in the planning objective of learned world models.
ECP's corrections still stay within one episode; training chunked policies~\citep{zhao2023act} on the recovery trajectories it produces, and locating the unfinished part of the goal without a proprioceptive branch, are natural next steps.

\clearpage
\bibliographystyle{plainnat}
\bibliography{references}

\begin{thebibliography}{48}
\providecommand{\natexlab}[1]{#1}
\providecommand{\url}[1]{\texttt{#1}}
\expandafter\ifx\csname urlstyle\endcsname\relax
  \providecommand{\doi}[1]{doi: #1}\else
  \providecommand{\doi}{doi: \begingroup \urlstyle{rm}\Url}\fi

\bibitem[Agarwal et~al.(2021)Agarwal, Schwarzer, Castro, Courville, and
  Bellemare]{agarwal2021statistical}
Rishabh Agarwal, Max Schwarzer, Pablo~Samuel Castro, Aaron~C. Courville, and
  Marc~G. Bellemare.
\newblock Deep reinforcement learning at the edge of the statistical precipice.
\newblock In \emph{Advances in Neural Information Processing Systems},
  volume~34, 2021.
\newblock URL
  \url{https://papers.neurips.cc/paper_files/paper/2021/hash/f514cec81cb148559cf475e7426eed5e-Abstract.html}.

\bibitem[Agrawal et~al.(2016)Agrawal, Nair, Abbeel, Malik, and
  Levine]{agrawal2016poking}
Pulkit Agrawal, Ashvin~V. Nair, Pieter Abbeel, Jitendra Malik, and Sergey
  Levine.
\newblock Learning to poke by poking: Experiential learning of intuitive
  physics.
\newblock In \emph{Advances in Neural Information Processing Systems},
  volume~29, 2016.
\newblock URL
  \url{https://papers.nips.cc/paper_files/paper/2016/hash/c203d8a151612acf12457e4d67635a95-Abstract.html}.

\bibitem[Assran et~al.(2023)Assran, Duval, Misra, Bojanowski, Vincent, Rabbat,
  LeCun, and Ballas]{assran2023ijepa}
Mahmoud Assran, Quentin Duval, Ishan Misra, Piotr Bojanowski, Pascal Vincent,
  Michael Rabbat, Yann LeCun, and Nicolas Ballas.
\newblock Self-supervised learning from images with a joint-embedding
  predictive architecture.
\newblock In \emph{IEEE/CVF Conference on Computer Vision and Pattern
  Recognition}, pages 15619--15629, 2023.
\newblock URL
  \url{https://openaccess.thecvf.com/content/CVPR2023/html/Assran_Self-Supervised_Learning_From_Images_With_a_Joint-Embedding_Predictive_Architecture_CVPR_2023_paper.html}.

\bibitem[Assran et~al.(2025)Assran, Bardes, Fan, Garrido, Howes, Komeili,
  Muckley, Rizvi, Roberts, Sinha, Zholus, Arnaud, Gejji, Martin, Robert~Hogan,
  Dugas, Bojanowski, Khalidov, Labatut, Massa, Szafraniec, Krishnakumar, Li,
  Ma, Chandar, Meier, LeCun, Rabbat, and Ballas]{assran2025vjepa2}
Mahmoud Assran, Adrien Bardes, David Fan, Quentin Garrido, Russell Howes,
  Mojtaba Komeili, Matthew Muckley, Ammar Rizvi, Claire Roberts, Koustuv Sinha,
  Artem Zholus, Sergio Arnaud, Abha Gejji, Ada Martin, Francois Robert~Hogan,
  Daniel Dugas, Piotr Bojanowski, Vasil Khalidov, Patrick Labatut, Francisco
  Massa, Marc Szafraniec, Kapil Krishnakumar, Yong Li, Xiaodong Ma, Sarath
  Chandar, Franziska Meier, Yann LeCun, Michael Rabbat, and Nicolas Ballas.
\newblock {V-JEPA 2}: Self-supervised video models enable understanding,
  prediction and planning.
\newblock \emph{arXiv preprint arXiv:2506.09985}, 2025.
\newblock URL \url{https://arxiv.org/abs/2506.09985}.

\bibitem[Balestriero and LeCun(2025)]{balestriero2025lejepa}
Randall Balestriero and Yann LeCun.
\newblock {LeJEPA}: Provable and scalable self-supervised learning without the
  heuristics.
\newblock \emph{arXiv preprint arXiv:2511.08544}, 2025.
\newblock URL \url{https://arxiv.org/abs/2511.08544}.

\bibitem[Bardes et~al.(2024)Bardes, Garrido, Ponce, Chen, Rabbat, LeCun,
  Assran, and Ballas]{bardes2024vjepa}
Adrien Bardes, Quentin Garrido, Jean Ponce, Xinlei Chen, Michael Rabbat, Yann
  LeCun, Mahmoud Assran, and Nicolas Ballas.
\newblock Revisiting feature prediction for learning visual representations
  from video.
\newblock \emph{Transactions on Machine Learning Research}, 2024.
\newblock URL \url{https://arxiv.org/abs/2404.08471}.

\bibitem[Chua et~al.(2018)Chua, Calandra, McAllister, and Levine]{chua2018pets}
Kurtland Chua, Roberto Calandra, Rowan McAllister, and Sergey Levine.
\newblock Deep reinforcement learning in a handful of trials using
  probabilistic dynamics models.
\newblock In \emph{Advances in Neural Information Processing Systems},
  volume~31, 2018.
\newblock URL \url{https://arxiv.org/abs/1805.12114}.

\bibitem[Eysenbach et~al.(2019)Eysenbach, Salakhutdinov, and
  Levine]{eysenbach2019sorb}
Benjamin Eysenbach, Ruslan Salakhutdinov, and Sergey Levine.
\newblock Search on the replay buffer: Bridging planning and reinforcement
  learning.
\newblock In \emph{Advances in Neural Information Processing Systems},
  volume~32, 2019.
\newblock URL
  \url{https://proceedings.neurips.cc/paper_files/paper/2019/hash/5c48ff18e0a47baaf81d8b8ea51eec92-Abstract.html}.

\bibitem[Farahmand et~al.(2017)Farahmand, Barreto, and
  Nikovski]{farahmand2017valueaware}
Amir-Massoud Farahmand, Andre Barreto, and Daniel Nikovski.
\newblock Value-aware loss function for model-based reinforcement learning.
\newblock In \emph{International Conference on Artificial Intelligence and
  Statistics}, volume~54 of \emph{Proceedings of Machine Learning Research},
  pages 1486--1494, 2017.
\newblock URL \url{https://proceedings.mlr.press/v54/farahmand17a.html}.

\bibitem[Finn and Levine(2017)]{finn2017foresight}
Chelsea Finn and Sergey Levine.
\newblock Deep visual foresight for planning robot motion.
\newblock In \emph{IEEE International Conference on Robotics and Automation},
  pages 2786--2793, 2017.
\newblock \doi{10.1109/ICRA.2017.7989324}.
\newblock URL \url{https://arxiv.org/abs/1610.00696}.

\bibitem[Garc{\'i}a et~al.(1989)Garc{\'i}a, Prett, and Morari]{garcia1989mpc}
Carlos~E. Garc{\'i}a, David~M. Prett, and Manfred Morari.
\newblock Model predictive control: Theory and practice---a survey.
\newblock \emph{Automatica}, 25\penalty0 (3):\penalty0 335--348, 1989.
\newblock \doi{10.1016/0005-1098(89)90002-2}.
\newblock URL \url{https://doi.org/10.1016/0005-1098(89)90002-2}.

\bibitem[Gelada et~al.(2019)Gelada, Kumar, Buckman, Nachum, and
  Bellemare]{gelada2019deepmdp}
Carles Gelada, Saurabh Kumar, Jacob Buckman, Ofir Nachum, and Marc~G.
  Bellemare.
\newblock {DeepMDP}: Learning continuous latent space models for representation
  learning.
\newblock In \emph{International Conference on Machine Learning}, volume~97,
  pages 2170--2179, 2019.
\newblock URL \url{https://proceedings.mlr.press/v97/gelada19a.html}.

\bibitem[Glover(1989)]{glover1989tabu}
Fred Glover.
\newblock Tabu search---part {I}.
\newblock \emph{ORSA Journal on Computing}, 1\penalty0 (3):\penalty0 190--206,
  1989.
\newblock \doi{10.1287/ijoc.1.3.190}.

\bibitem[Ha and Schmidhuber(2018)]{ha2018worldmodels}
David Ha and J{\"u}rgen Schmidhuber.
\newblock World models.
\newblock \emph{arXiv preprint arXiv:1803.10122}, 2018.
\newblock URL \url{https://arxiv.org/abs/1803.10122}.

\bibitem[Hafner et~al.(2019)Hafner, Lillicrap, Fischer, Villegas, Ha, Lee, and
  Davidson]{hafner2019planet}
Danijar Hafner, Timothy Lillicrap, Ian Fischer, Ruben Villegas, David Ha,
  Honglak Lee, and James Davidson.
\newblock Learning latent dynamics for planning from pixels.
\newblock In \emph{International Conference on Machine Learning}, volume~97 of
  \emph{Proceedings of Machine Learning Research}, pages 2555--2565, 2019.
\newblock URL \url{https://proceedings.mlr.press/v97/hafner19a.html}.

\bibitem[Hafner et~al.(2020)Hafner, Lillicrap, Ba, and
  Norouzi]{hafner2020dreamer}
Danijar Hafner, Timothy Lillicrap, Jimmy Ba, and Mohammad Norouzi.
\newblock Dream to control: Learning behaviors by latent imagination.
\newblock In \emph{International Conference on Learning Representations}, 2020.
\newblock URL \url{https://arxiv.org/abs/1912.01603}.

\bibitem[Hansen et~al.(2024)Hansen, Su, and Wang]{hansen2024tdmpc2}
Nicklas Hansen, Hao Su, and Xiaolong Wang.
\newblock {TD-MPC2}: Scalable, robust world models for continuous control.
\newblock In \emph{International Conference on Learning Representations}, 2024.
\newblock URL \url{https://arxiv.org/abs/2310.16828}.

\bibitem[H{\'e}naff et~al.(2019)H{\'e}naff, Goris, and
  Simoncelli]{henaff2019straightening}
Olivier~J. H{\'e}naff, Robbe L.~T. Goris, and Eero~P. Simoncelli.
\newblock Perceptual straightening of natural videos.
\newblock \emph{Nature Neuroscience}, 22\penalty0 (6):\penalty0 984--991, 2019.
\newblock \doi{10.1038/s41593-019-0377-4}.

\bibitem[Henderson et~al.(2018)Henderson, Islam, Bachman, Pineau, Precup, and
  Meger]{henderson2018matters}
Peter Henderson, Riashat Islam, Philip Bachman, Joelle Pineau, Doina Precup,
  and David Meger.
\newblock Deep reinforcement learning that matters.
\newblock In \emph{AAAI Conference on Artificial Intelligence}, volume~32,
  2018.
\newblock \doi{10.1609/aaai.v32i1.11694}.
\newblock URL \url{https://arxiv.org/abs/1709.06560}.

\bibitem[Kang et~al.(2026)Kang, Oh, Kim, and Lee]{kang2026anisowm}
Mingu Kang, Yoori Oh, Sookyung Kim, and Joonseok Lee.
\newblock Anisotropic representations improve planning in {JEPA} world models.
\newblock \emph{arXiv preprint arXiv:2609.37441}, 2026.
\newblock URL \url{https://arxiv.org/abs/2609.37441}.

\bibitem[Khatib(1986)]{khatib1986potential}
Oussama Khatib.
\newblock Real-time obstacle avoidance for manipulators and mobile robots.
\newblock \emph{The International Journal of Robotics Research}, 5\penalty0
  (1):\penalty0 90--98, 1986.
\newblock \doi{10.1177/027836498600500106}.
\newblock URL
  \url{https://cs.stanford.edu/groups/manips/publications/pdfs/Khatib_1986_IJRR.pdf}.

\bibitem[Koren and Borenstein(1991)]{koren1991potential}
Yoram Koren and Johann Borenstein.
\newblock Potential field methods and their inherent limitations for mobile
  robot navigation.
\newblock In \emph{IEEE International Conference on Robotics and Automation},
  pages 1398--1404, 1991.
\newblock \doi{10.1109/ROBOT.1991.131810}.

\bibitem[Laskey et~al.(2017)Laskey, Lee, Fox, Dragan, and
  Goldberg]{laskey2017dart}
Michael Laskey, Jonathan Lee, Roy Fox, Anca Dragan, and Ken Goldberg.
\newblock {DART}: Noise injection for robust imitation learning.
\newblock In \emph{Proceedings of the 1st Annual Conference on Robot Learning},
  volume~78 of \emph{Proceedings of Machine Learning Research}, pages 143--156.
  PMLR, 2017.
\newblock URL \url{https://proceedings.mlr.press/v78/laskey17a.html}.

\bibitem[Lin et~al.(2026)Lin, Yiyang, Zhou, Pu, Li, Zhang, Fang, and
  Wang]{lin2026se}
Chen Lin, Tu~Yiyang, Jiacheng Zhou, Haotian Pu, Bin Li, Longtai Zhang,
  Shuangkang Fang, and Hongwei Wang.
\newblock {SE-JEPA}: Self-evolving latent world models.
\newblock \emph{arXiv preprint arXiv:2611.39434}, 2026.

\bibitem[Liu et~al.(2026)Liu, Wu, Wen, You, Zhang, Hao, Lin, and
  Su]{liu2026djepa}
Shuaijun Liu, Chengyu Wu, Qifu Wen, Feiyang You, Chenglong Zhang, Shuyang Hao,
  Xi~Lin, and Ningxin Su.
\newblock {D-JEPA}: A decision-aligned latent world model.
\newblock \emph{arXiv preprint arXiv:2609.24749}, 2026.
\newblock URL \url{https://arxiv.org/abs/2609.24749}.

\bibitem[Lynch and Mason(1996)]{lynch1996pushing}
Kevin~M. Lynch and Matthew~T. Mason.
\newblock Stable pushing: Mechanics, controllability, and planning.
\newblock \emph{The International Journal of Robotics Research}, 15\penalty0
  (6):\penalty0 533--556, 1996.
\newblock \doi{10.1177/027836499601500602}.

\bibitem[Maes et~al.(2026)Maes, Le~Lidec, Scieur, LeCun, and
  Balestriero]{maes2026lewm}
Lucas Maes, Quentin Le~Lidec, Damien Scieur, Yann LeCun, and Randall
  Balestriero.
\newblock {LeWorldModel}: Stable end-to-end joint-embedding predictive
  architecture from pixels.
\newblock \emph{arXiv preprint arXiv:2603.19312}, 2026.
\newblock URL \url{https://arxiv.org/abs/2603.19312}.

\bibitem[Mete et~al.(2026)Mete, Kalathil, and Kumar]{mete2026optta}
Akshay Mete, Dileep Kalathil, and P.~R. Kumar.
\newblock Adapt for planning, not just prediction: Optimistic test-time world
  model adaptation.
\newblock \emph{arXiv preprint arXiv:2610.35636}, 2026.
\newblock URL \url{https://arxiv.org/abs/2610.35636}.
\newblock CoRL 2026 Workshop on Pretrain to Adapt.

\bibitem[Nagabandi et~al.(2018)Nagabandi, Kahn, Fearing, and
  Levine]{nagabandi2018neural}
Anusha Nagabandi, Gregory Kahn, Ronald~S. Fearing, and Sergey Levine.
\newblock Neural network dynamics for model-based deep reinforcement learning
  with model-free fine-tuning.
\newblock In \emph{IEEE International Conference on Robotics and Automation},
  pages 7559--7566, 2018.
\newblock \doi{10.1109/ICRA.2018.8463189}.

\bibitem[Nair et~al.(2023)Nair, Rajeswaran, Kumar, Finn, and
  Gupta]{nair2022r3m}
Suraj Nair, Aravind Rajeswaran, Vikash Kumar, Chelsea Finn, and Abhinav Gupta.
\newblock {R3M}: A universal visual representation for robot manipulation.
\newblock In \emph{Proceedings of the 6th Conference on Robot Learning}, pages
  892--909, 2023.
\newblock URL \url{https://proceedings.mlr.press/v205/nair23a.html}.

\bibitem[Oquab et~al.(2024)Oquab, Darcet, Moutakanni, Vo, Szafraniec, Khalidov,
  Fernandez, Haziza, Massa, El-Nouby, Assran, Ballas, Galuba, Howes, Huang, Li,
  Misra, Rabbat, Sharma, Synnaeve, Xu, J{\'e}gou, Mairal, Labatut, Joulin, and
  Bojanowski]{oquab2024dinov2}
Maxime Oquab, Timoth{\'e}e Darcet, Th{\'e}o Moutakanni, Huy Vo, Marc
  Szafraniec, Vasil Khalidov, Pierre Fernandez, Daniel Haziza, Francisco Massa,
  Alaaeldin El-Nouby, Mahmoud Assran, Nicolas Ballas, Wojciech Galuba, Russell
  Howes, Po-Yao Huang, Shang-Wen Li, Ishan Misra, Michael Rabbat, Vasu Sharma,
  Gabriel Synnaeve, Hu~Xu, Herv{\'e} J{\'e}gou, Julien Mairal, Patrick Labatut,
  Armand Joulin, and Piotr Bojanowski.
\newblock {DINOv2}: Learning robust visual features without supervision.
\newblock \emph{Transactions on Machine Learning Research}, 2024.
\newblock URL \url{https://arxiv.org/abs/2304.07193}.

\bibitem[Pertsch et~al.(2021)Pertsch, Lee, and Lim]{pertsch2021spirl}
Karl Pertsch, Youngwoon Lee, and Joseph Lim.
\newblock Accelerating reinforcement learning with learned skill priors.
\newblock In \emph{Proceedings of the 2020 Conference on Robot Learning},
  volume 155 of \emph{Proceedings of Machine Learning Research}, pages
  188--204, 2021.
\newblock URL \url{https://proceedings.mlr.press/v155/pertsch21a.html}.

\bibitem[Pinneri et~al.(2021)Pinneri, Sawant, Blaes, Achterhold, Stueckler,
  Rolinek, and Martius]{pinneri2021icem}
Cristina Pinneri, Shambhuraj Sawant, Sebastian Blaes, Jan Achterhold, Joerg
  Stueckler, Michal Rolinek, and Georg Martius.
\newblock Sample-efficient cross-entropy method for real-time planning.
\newblock In \emph{Proceedings of the 2020 Conference on Robot Learning},
  volume 155, pages 1049--1065, 2021.
\newblock URL \url{https://proceedings.mlr.press/v155/pinneri21a.html}.

\bibitem[Ross et~al.(2011)Ross, Gordon, and Bagnell]{ross2011dagger}
Stephane Ross, Geoffrey Gordon, and Drew Bagnell.
\newblock A reduction of imitation learning and structured prediction to
  no-regret online learning.
\newblock In \emph{Proceedings of the Fourteenth International Conference on
  Artificial Intelligence and Statistics}, volume~15 of \emph{Proceedings of
  Machine Learning Research}, pages 627--635, 2011.
\newblock URL \url{https://proceedings.mlr.press/v15/ross11a.html}.

\bibitem[Rubinstein(1999)]{rubinstein1999cem}
Reuven Rubinstein.
\newblock The cross-entropy method for combinatorial and continuous
  optimization.
\newblock \emph{Methodology and Computing in Applied Probability}, 1\penalty0
  (2):\penalty0 127--190, 1999.
\newblock \doi{10.1023/A:1010091220143}.

\bibitem[Srinivas et~al.(2018)Srinivas, Jabri, Abbeel, Levine, and
  Finn]{srinivas2018upn}
Aravind Srinivas, Allan Jabri, Pieter Abbeel, Sergey Levine, and Chelsea Finn.
\newblock Universal planning networks: Learning generalizable representations
  for visuomotor control.
\newblock In \emph{International Conference on Machine Learning}, volume~80,
  pages 4732--4741, 2018.
\newblock URL \url{https://proceedings.mlr.press/v80/srinivas18b.html}.

\bibitem[Sun et~al.(2020)Sun, Wang, Liu, Miller, Efros, and Hardt]{sun2020ttt}
Yu~Sun, Xiaolong Wang, Zhuang Liu, John Miller, Alexei Efros, and Moritz Hardt.
\newblock Test-time training with self-supervision for generalization under
  distribution shifts.
\newblock In \emph{International Conference on Machine Learning}, volume 119,
  pages 9229--9248, 2020.
\newblock URL \url{https://proceedings.mlr.press/v119/sun20b.html}.

\bibitem[Sutton(1991)]{sutton1991dyna}
Richard~S. Sutton.
\newblock {Dyna}, an integrated architecture for learning, planning, and
  reacting.
\newblock \emph{ACM SIGART Bulletin}, 2\penalty0 (4):\penalty0 160--163, 1991.
\newblock \doi{10.1145/122344.122377}.

\bibitem[Tirumala et~al.(2022)Tirumala, Galashov, Noh, Hasenclever, Pascanu,
  Schwarz, Desjardins, Czarnecki, Ahuja, Teh, and
  Heess]{tirumala2022behaviorpriors}
Dhruva Tirumala, Alexandre Galashov, Hyeonwoo Noh, Leonard Hasenclever, Razvan
  Pascanu, Jonathan Schwarz, Guillaume Desjardins, Wojciech~Marian Czarnecki,
  Arun Ahuja, Yee~Whye Teh, and Nicolas Heess.
\newblock Behavior priors for efficient reinforcement learning.
\newblock \emph{Journal of Machine Learning Research}, 23\penalty0
  (221):\penalty0 1--68, 2022.
\newblock URL \url{https://jmlr.org/papers/v23/20-1038.html}.

\bibitem[Wang et~al.(2021)Wang, Shelhamer, Liu, Olshausen, and
  Darrell]{wang2021tent}
Dequan Wang, Evan Shelhamer, Shaoteng Liu, Bruno Olshausen, and Trevor Darrell.
\newblock Tent: Fully test-time adaptation by entropy minimization.
\newblock In \emph{International Conference on Learning Representations}, 2021.
\newblock URL \url{https://arxiv.org/abs/2006.10726}.

\bibitem[Wang et~al.(2026{\natexlab{a}})Wang, Bounou, LeCun, and
  Ren]{wang2026adajepa}
Ying Wang, Oumayma Bounou, Yann LeCun, and Mengye Ren.
\newblock {AdaJEPA}: An adaptive latent world model.
\newblock \emph{arXiv preprint arXiv:2606.32026}, 2026{\natexlab{a}}.
\newblock URL \url{https://arxiv.org/abs/2606.32026}.

\bibitem[Wang et~al.(2026{\natexlab{b}})Wang, Bounou, Zhou, Balestriero,
  Rudner, LeCun, and Ren]{wang2026straightening}
Ying Wang, Oumayma Bounou, Gaoyue Zhou, Randall Balestriero, Tim G.~J. Rudner,
  Yann LeCun, and Mengye Ren.
\newblock Temporal straightening for latent planning.
\newblock In \emph{International Conference on Machine Learning}, volume 306,
  pages 125168--125196, 2026{\natexlab{b}}.
\newblock URL \url{https://proceedings.mlr.press/v306/wang26n.html}.

\bibitem[Watter et~al.(2015)Watter, Springenberg, Boedecker, and
  Riedmiller]{watter2015embed}
Manuel Watter, Jost~Tobias Springenberg, Joschka Boedecker, and Martin
  Riedmiller.
\newblock Embed to control: A locally linear latent dynamics model for control
  from raw images.
\newblock In \emph{Advances in Neural Information Processing Systems},
  volume~28, 2015.
\newblock URL
  \url{https://proceedings.neurips.cc/paper_files/paper/2015/hash/a1afc58c6ca9540d057299ec3016d726-Abstract.html}.

\bibitem[Williams et~al.(2017)Williams, Aldrich, and
  Theodorou]{williams2017mppi}
Grady Williams, Andrew Aldrich, and Evangelos~A. Theodorou.
\newblock Model predictive path integral control: From theory to parallel
  computation.
\newblock \emph{Journal of Guidance, Control, and Dynamics}, 40\penalty0
  (2):\penalty0 344--357, 2017.
\newblock \doi{10.2514/1.G001921}.

\bibitem[Yin et~al.(2026)Yin, Yin, Chen, Liu, Li, and Lin]{yin2026ddpwm}
Shicheng Yin, Kaixuan Yin, Weixing Chen, Yang Liu, Guanbin Li, and Liang Lin.
\newblock {DDP-WM}: Disentangled dynamics prediction for efficient world
  models.
\newblock In \emph{Proceedings of the 43rd International Conference on Machine
  Learning}, volume 306, pages 149240--149258. PMLR, 2026.
\newblock URL \url{https://proceedings.mlr.press/v306/yin26l.html}.

\bibitem[Yu et~al.(2016)Yu, Bauza, Fazeli, and Rodriguez]{yu2016pushing}
Kuan-Ting Yu, Maria Bauza, Nima Fazeli, and Alberto Rodriguez.
\newblock More than a million ways to be pushed: A high-fidelity experimental
  dataset of planar pushing.
\newblock In \emph{IEEE/RSJ International Conference on Intelligent Robots and
  Systems}, pages 30--37, 2016.
\newblock \doi{10.1109/IROS.2016.7758091}.

\bibitem[Zhao et~al.(2023)Zhao, Kumar, Levine, and Finn]{zhao2023act}
Tony~Z. Zhao, Vikash Kumar, Sergey Levine, and Chelsea Finn.
\newblock Learning fine-grained bimanual manipulation with low-cost hardware.
\newblock In \emph{Proceedings of Robotics: Science and Systems}, 2023.
\newblock \doi{10.15607/RSS.2023.XIX.016}.
\newblock URL \url{https://www.roboticsproceedings.org/rss19/p016.html}.

\bibitem[Zhou et~al.(2025)Zhou, Pan, LeCun, and Pinto]{zhou2025dinowm}
Gaoyue Zhou, Hengkai Pan, Yann LeCun, and Lerrel Pinto.
\newblock {DINO-WM}: World models on pre-trained visual features enable
  zero-shot planning.
\newblock In \emph{International Conference on Machine Learning}, volume 267 of
  \emph{Proceedings of Machine Learning Research}, pages 79115--79135, 2025.
\newblock URL \url{https://proceedings.mlr.press/v267/zhou25t.html}.

\end{thebibliography}

\beginappendix
\renewcommand{\thetable}{\Roman{table}}
\renewcommand{\thefigure}{\Roman{figure}}
\numberwithin{equation}{section}
\renewcommand{\topfraction}{0.92}
\renewcommand{\bottomfraction}{0.6}
\renewcommand{\textfraction}{0.06}
\renewcommand{\floatpagefraction}{0.6}
\setcounter{topnumber}{3}
\setcounter{totalnumber}{4}
\raggedbottom

\label{app:contents}
\startcontents[appendix]
\begingroup
\footnotesize
\printcontents[appendix]{l}{1}{\setcounter{tocdepth}{2}}
\endgroup

\vspace{1.5em}
\section{Implementation Details}
\label{sec:implementation}
Throughout the appendix, Frozen and AdaJEPA denote the ResNet world model with weights fixed or updated online, Released and Data aug.\ the published and interaction-biased checkpoints, and Native planning without ECP; Rescue/harm count native failures solved and native successes lost. Tasks, budgets, and success tolerances follow \cref{tab:suite}, and \cref{tab:parameters} lists all planning and ECP settings. Experiments mainly run on a server with eight RTX 5090 GPUs; the cost analysis in \cref{sec:cost} uses a single RTX 3090.

\begin{table*}[t]
\centering
\caption{\textbf{Planning and ECP settings for ResNet world models.} Values for PushObj, PushT, and Maze. Loss-gate settings apply only when the world model is updated online (AdaJEPA); $\kappa=0$ or $b=1$ disables the memory or the goal reweighting.}
\label{tab:parameters}
\small
\begin{tabular}{p{0.20\textwidth}p{0.47\textwidth}p{0.23\textwidth}}
\toprule
Symbol & Meaning & Value or domain\\
\midrule
$d_v,d_p$ & Flattened visual and proprioceptive branch dimensions & 384, 10\\
$A=(a_1,\ldots,a_H)$ & Candidate sequence; each $a_h$ contains five control calls & 25 control calls total\\
$H,\hat z_{t,h}$ & Predicted latent horizon and its $h$-th state & $H=5$\\
$W,r_t,w_t$ & Motion window, normalized displacement, and trigger weight & $W=3$; $w_t\in[0,1]$\\
$\gamma_{\rm lo},\gamma_{\rm hi}$ & Full-weight and zero-weight motion thresholds & 0.15, 0.45 (main PushObj); 0.05, 0.15 (PushT, Maze, component studies)\\
$\epsilon$ & Numerical floor for squared distances and loss ratios & $10^{-12}$\\
$\beta,\kappa$ & Squared-radius fraction and regularizer strength & 0.25, 2\\
$\alpha_t,b$ & Current proprioceptive weight and trigger multiplier & $\alpha_t\in\{1,10\}$; $b=10$\\
$W_g,\tau_g$ & Separation of loss windows and relative-improvement threshold & 3 replans, 0.05\\
$b_c,\sigma_c,\eta_i$ & Collection bias, per-axis noise scale, and standard Gaussian noise & 9 px, 10 px, $\mathcal N(0,I_2)$\\
$a_{\max},n_{\rm exec}$ & Action-offset magnitude cap and number of executed controls & 15 px, 5 calls\\
Training trajectories & Interaction-biased PushObj per seen shape & 4,000 train, 1,000 validation\\
Success tolerances & Joint position and wrapped orientation errors (PushObj/PushT), goal distance (Maze) & 20 px and $\pi/9$, 0.5 units\\
\bottomrule
\end{tabular}
\end{table*}

\subsection{World Model, Data, and Training}
\label{sec:training-details}
For PushObj and PushT, a SmallResNetGeM encoder produces a 384-dimensional visual embedding, and a 6-layer action-conditioned Transformer predictor (16 heads, feed-forward width 2048, dropout 0.1) predicts future latents. Proprioceptive states and 5-control action blocks are mapped by learned 10-dimensional linear embeddings. Each training window contains four observations spaced five controls apart; the predictor uses the first three as context and predicts each one-step-shifted successor.

Training minimizes the one-step latent prediction error together with Temporal Straightening (TS)~\citep{wang2026straightening}, which encourages consecutive changes of the visual embedding to point in the same direction:
\begin{equation}
\begin{split}
\mathcal L={}&\frac{1}{3d_o}\sum_{i=0}^{2}\norm{\hat z_{i+1}-\operatorname{sg}(z_{i+1})}^2\\
&+\lambda_{\rm TS}\operatorname{mean}_i\bigl[1-\cos(\Delta z_i^v,\Delta z_{i+1}^v)\bigr],
\end{split}
\end{equation}
where $\hat z_{i+1}$ is the predicted latent of dimension $d_o$, $\operatorname{sg}$ denotes stop-gradient, and $\Delta z_i^v$ is the change in the visual embedding between consecutive frames. Pairs in which either change has a norm below $10^{-6}$ are excluded. Unlike the planning metric in \cref{eq:metric}, the prediction loss weights all latent coordinates equally, and TS acts only on the visual embedding.

To build the interaction-biased dataset (\cref{sec:data}), each source action $u_i$ at step $i$ is perturbed as $\tilde u_i=u_i+b_c\operatorname{unit}(c_i-p_i)+\sigma_c\eta_i$, where $\operatorname{unit}(\cdot)$ normalizes a nonzero vector, $c_i,p_i\in\R^2$ are the object center and pusher position, $\eta_i\sim\mathcal N(0,I_2)$, and $b_c,\sigma_c$ set the bias and noise scales (\cref{tab:parameters}). The dataset contains 4,000 training and 1,000 validation trajectories for each seen shape (L, Z, +, T), with training and validation drawn from disjoint source pools. Source placements use up to four retries with 20-pixel position and 0.3-radian orientation jitter, and the simulator receives pixel displacements divided by 100. We keep only trajectories that involve physical contact and move less than 80 pixels per action block. The augmented-data checkpoints are trained for three epochs (TS weight 0.01, effective batch size 64, bf16) on 1,630,266 training and 403,951 validation windows. The encoder is optimized with Adam at a learning rate of $10^{-5}$, and the predictor and embedders with AdamW at $5\times10^{-4}$ and weight decay 0.01, both with default momentum and constant learning rates. The checkpoint used for the headline results additionally trains a detached pixel decoder, which planning does not use. For Maze, we use the published SmallResNet checkpoint without GeM pooling (TS weight 0.001). Both released checkpoints are epoch-3 snapshots of a five-epoch schedule.

\subsection{Planning and Online Adaptation}
\label{sec:planning-details}
The GD planner runs 100 Adam iterations per replan, with the learning rate decayed from 0.1 to zero by a cosine schedule. The first plan is initialized with zero displacements; later plans are warm-started from the unexecuted part of the previous plan, shifted and zero-padded. No action noise is added. PushObj uses the terminal goal distance for the first five replans and the all-frame objective afterward,
\begin{equation}
J_{\rm all}(A;\alpha)=
\frac{\sum_{h=0}^{H}2^h D_\alpha(\hat z_{t,h}(A),z_g)}
     {(H+1)\sum_{h=0}^{H}2^h},
\label{eq:baseexact}
\end{equation}
where $h=0$ denotes the current observation. Maze uses \cref{eq:baseexact} at every replan.

AdaJEPA updates the model after each executed block on the five most recent transitions, using the one-step prediction loss without the straightening term. It adapts the last Transformer block and the final normalization layer with a learning rate of $5\times10^{-4}$, and the encoder output projection with $10^{-5}$. Each update uses a freshly initialized Adam optimizer, and every episode starts from the offline checkpoint. After each block, the controller measures the prediction loss, updates the model, detects stalls with the updated encoder, and stores the current observation if a stall is detected. Each planning call re-encodes the goal and all stored memories with the current encoder. With first-stall activation, $S$ and $P$ take effect from the next plan. The loss gate (\cref{sec:gate}) uses the mean squared one-step prediction error $\ell_t$ on the newest executed transition, measured before its weight update, and its short running mean $\bar\ell_t$. With the relative improvement $q_t=(\bar\ell_{t-W_g}-\bar\ell_t)/\max\{\bar\ell_{t-W_g},\epsilon\}$, the gate opens at the first step with $w_t>0$ and $q_t<\tau_g$, and stays open; stored memories are used only from then on. Each new stall renews $P$, and on PushObj, detection starts after ten replans. The detection window spans $W=3$ feedback steps (one completed replan on PushObj, PushT, and Maze; one push on Rope) after this task-specific warm-up. On Rope, the thresholds are $\gamma_{\rm lo}=0.05$ and $\gamma_{\rm hi}=0.15$, memories carry unit weights, and they are used after five warm-up pushes.

\subsection{Evaluation Protocols}
\label{sec:paired}\label{sec:pushobj-comparison}
\paragraph{Paired evaluation.}
Runs with and without ECP share task instances, checkpoints, seeds, and budgets, and their objectives coincide until the first intervention. We verified that actions and states are identical over this shared prefix. Tasks without a trigger therefore keep their native outcome, while variants that modify the objective from the first step are rerun on all tasks. We report \emph{rescues} (native failure, ECP success) and \emph{harms} (native success, ECP failure), and compare them with an exact two-sided McNemar test. Success is checked at replan boundaries unless stated otherwise.

\paragraph{PushObj and PushT.}
For Table~\ref{tab:main} in the main text, DINO-WM and LeWM are evaluated on an archived PushObj task list, and the ResNet controllers on a second list with the same shapes. CEM uses 200 candidates, 30 elites, and ten iterations. The PushT shifts are Gaussian blur ($\sigma=2$), salt-and-pepper noise (1\% salt and 1\% pepper), darkening by an intensity factor of 0.9, and red recoloring of the agent, the T-block, or the goal. DINO-WM replans every 25 controls with a terminal-frame cost, using either 100 GD steps or CEM with 300 candidates, 30 elites, and 30 iterations. LeWM (GD) and the ResNet controllers replan every five controls, and LeWM CEM and DDP-WM CEM use the PushObj CEM settings. For the ResNet controllers, ECP uses the PushObj component setting without further tuning.

\paragraph{Maze.}
In the original loss-gated protocol, detection starts after four replans. A medium-route protocol also tests earlier intervention: the detector observes every control over a rolling 15-control window and stores at most one memory per five-control step, and each run ends at the goal tolerance or after 30 steps. Results pool 50 matched routes per seed over three seeds, and the threshold and activation comparisons use separate route sets.

\paragraph{Rope.}
CEM uses 300 candidates, 30 elites, and ten iterations, and each plan predicts and executes three pushes. Because Rope plans with a terminal-frame objective, the memory amplitude equals the goal distance, without averaging over the horizon. In Figure~\ref{fig:rope-cd} in the main text, the CD of a successful run is held at its final value after success, and the shaded band shows the spread across seed means.

\section{Properties of the Stagnation Memory}
\label{sec:properties}
\Cref{sec:memory} states two properties of the memory penalty: it never penalizes the goal, and it pushes predicted states away from a stalled state while keeping the objective smooth. We prove both below. Each memory kernel (\cref{eq:kernel}) equals one at the stored state, decays with distance, and is exactly zero once the squared distance exceeds a fraction $\beta$ of the memory's squared distance to the goal (\cref{sec:memory}). Distance here is the weighted Euclidean norm underlying \cref{eq:metric}, which satisfies the triangle inequality.

\paragraph{Goal exclusion.}
Measured in this norm, the support of a kernel extends from the memory only a fraction $\sqrt\beta$ of the way to the goal, \ie, halfway for $\beta=0.25$. By the triangle inequality, any state whose distance to the goal is less than the remaining fraction $1-\sqrt\beta$ of the memory--goal distance lies outside the support. The kernel and its gradient are therefore zero throughout a neighborhood of the goal, so no memory adds cost or gradient at the goal. The only exception is a memory almost at the goal, whose radius falls below the numerical floor of $10^{-12}$; its amplitude, which is proportional to its goal distance, is then negligible.

\paragraph{Smooth local repulsion.}
The kernel is the squared hinge of the normalized distance to the memory $m_j$, so it is continuously differentiable. Inside its support, its gradient is
\begin{equation}
 \nabla_zK_j(z)=-\frac{4}{\rho_j}
 \Bigl(1-\frac{D(z,m_j)}{\rho_j}\Bigr)Q(z-m_j),
 \label{eq:kernelgradient}
\end{equation}
where $\rho_j$ is the kernel radius and $Q$ is the diagonal weight matrix of the metric. The gradient vanishes continuously at the boundary of the support and is zero outside it, so the objective has no discontinuities. A descent step on the kernel thus moves a predicted state away from the memory.

\paragraph{Implications for planning.}
The memory changes the objective only near stalled states. Plans whose predicted states stay outside every support are optimized exactly as in native planning, and the repulsive gradient reaches the actions through the world model's action Jacobian. Repeated stalls near the same configuration add overlapping kernels and strengthen the penalty there. The proprioception-only variant in \cref{tab:memory-strength} computes the kernel distance and radius from proprioceptive coordinates alone and keeps the full-latent amplitude.

\section{Robustness to Visual Shifts}
\label{sec:pusht-extension}\label{sec:benchmark}
\Cref{tab:pusht-ecp} gives the complete PushT results summarized in the main paper; each pair of rows toggles ECP while keeping the checkpoint and update rule fixed. ECP almost never lowers success, and its largest gains under shift occur with the frozen augmented-data checkpoint, \eg, 14 points under blur and 16 points with a red goal. \Cref{tab:extra-baselines} compares stronger fixed visual representations: R3M, DINOv2 CLS, and DDP-WM all average below both of our controllers.

\begin{table*}[t]
\centering
\caption{\textbf{PushT success with and without ECP.} Success (\%) under clean observations and six visual shifts for the ResNet world model. Avg.\ excludes Clean, S\&P is salt-and-pepper noise, and bold marks our full controllers. ECP raises the average in all four settings.}
\label{tab:pusht-ecp}
\small
\setlength{\tabcolsep}{3.7pt}
\begin{tabular*}{\textwidth}{@{\extracolsep{\fill}}llcrrrrrrrr@{}}
\toprule
Checkpoint & Updates & ECP & Clean & Blur & S\&P & Dark & Red agent & Red object & Red goal & Avg.\\
\midrule
Released & Frozen & Off & 60 & 50 & 60 & 52 & 56 & 10 & 36 & 44.0\\
Released & Frozen & On & 68 & 56 & 60 & 58 & 56 & 10 & 38 & 46.3\\
Released & AdaJEPA & Off & 82 & 76 & 76 & 76 & 60 & 10 & 40 & 56.3\\
Released & AdaJEPA & On & 84 & 80 & 78 & 80 & 62 & 10 & 40 & 58.3\\
\midrule
Data aug. & Frozen & Off & 72 & 58 & 62 & 70 & 56 & 12 & 18 & 46.0\\
Data aug. & Frozen & \textbf{On} & 82 & 72 & 70 & 78 & 68 & 12 & 34 & \textbf{55.7}\\
Data aug. & AdaJEPA & Off & 86 & 82 & 80 & 86 & 64 & 16 & 42 & 61.7\\
Data aug. & AdaJEPA & \textbf{On} & 86 & 86 & 80 & 88 & 68 & 18 & 42 & \textbf{63.7}\\
\bottomrule
\end{tabular*}
\end{table*}
\begin{table}[t]
\centering
\caption{\textbf{Representation baselines on shifted PushT.} Success (\%) of world models built on fixed R3M, DINOv2 (CLS token), and DDP-WM representations and planned with CEM, compared with our two controllers from \cref{tab:main}. Agent, Object, and Goal are recolored red. Both of our controllers achieve a higher average.}
\label{tab:extra-baselines}
\small\setlength{\tabcolsep}{2.4pt}
\begin{tabular}{lrrrrrrr}
\toprule
Method & Blur & S\&P & Dark & Agent & Object & Goal & Avg.\\
\midrule
R3M~\citep{nair2022r3m} &30&16&2&32&32&18&21.7\\
DINO CLS~\citep{oquab2024dinov2} &30&16&56&42&22&42&34.7\\
DDP-WM~\citep{yin2026ddpwm} &56&22&66&62&42&68&52.7\\
\midrule
Ours (frozen) &72&70&78&68&12&34&55.7\\
Ours (AdaJEPA) &86&80&88&68&18&42&63.7\\
\bottomrule
\end{tabular}
\end{table}

\section{Transfer Across World Models}
\label{sec:backbone}
\label{sec:dinowm}
\paragraph{LeWM.}
We train matched LeWM models~\citep{maes2026lewm} on random or interaction-biased actions (16k training and 4k validation trajectories, ten epochs) and evaluate them with fixed weights on the 350 PushObj tasks. Because LeWM has no separate proprioceptive goal branch, we instantiate $P$ on the predicted pusher positions: after a stall, a contact-directed term guides the pusher toward a contact waypoint $q$ computed from the observed object pose and geometry,
\begin{equation}
 J_{\rm contact}(A)=10\operatorname{mean}_{k,d}
 \left(\frac{\hat p_{k,d}(A)-q_d}{\sigma_{p,d}}\right)^2,
 \label{eq:contact}
\end{equation}
where the mean runs over both coordinates of the five predicted pusher positions, which follow differentiable PD dynamics, and each coordinate is normalized by its dataset standard deviation. Like $P$ on the ResNet model, the term is temporary (four replans per trigger, at most seven per episode); detection uses a 50-control warm-up and thresholds of 0.15 and 0.45.

In \cref{tab:lewm-contact}, optimizing this term through the world model outperforms prescribing pusher offsets directly, so the gain comes from planning through the learned dynamics. Among the 134 stalled tasks, it raises the number of tasks that reach contact within 15 controls from 46 to 82, and the number that reduce object error by more than 5~px from 11 to 34.

\begin{table}[t]
\centering
\caption{\textbf{ECP variants on LeWM for PushObj.} Successes out of 350 tasks for LeWM with fixed weights, trained on random or interaction-biased actions. Contact $P$ is the contact-directed form of $P$ (\cref{eq:contact}), optimized through the world model; offset rows instead prescribe a pusher displacement. Only the contact-directed term clearly improves success.}
\label{tab:lewm-contact}
\small
\begin{tabular}{lrr}
\toprule
Planner & Success / 350 & Rate (\%)\\
\midrule
\multicolumn{3}{l}{\emph{Random actions}}\\
Native &166&47.4\\
ECP (contact $P$) &186&53.1\\
\midrule
\multicolumn{3}{l}{\emph{Interaction-biased actions}}\\
Native &215&61.4\\
Stagnation memory $S$ &216&61.7\\
$S$ + latent pusher reweighting &217&62.0\\
Intermittent contact offset &215&61.4\\
Four-replan offset, cap 15 px &218&62.3\\
Four-replan offset, 3--20 px &217&62.0\\
Contact $P$, weight 20 &227&64.9\\
\textbf{Contact \boldmath$P$, weight 10 (ours)} &231&\textbf{66.0}\\
\bottomrule
\end{tabular}
\end{table}

\paragraph{DINO-WM.}
In \cref{tab:dinowm-aug}, the two DINO-WM models differ only in their training actions; both share the architecture, the three-epoch schedule, and native CEM planning with six replans of 25 controls. Interaction-biased data improve success on every shape.

\begin{table}[t]
\centering
\caption{\textbf{Interaction-biased data for DINO-WM.} PushObj success (\%) of DINO-WM with fixed weights and CEM, trained on ordinary or interaction-biased actions and planned without ECP. The interaction-biased data roughly double the average success.}
\label{tab:dinowm-aug}
\small
\setlength{\tabcolsep}{3.4pt}
\begin{tabular}{lrrrrrrrr}
\toprule
Training data & I & L & Sq. & Z & sT & $+$ & T & Avg.\\
\midrule
Ordinary actions &8&42&4&20&24&34&40&24.6\\
\textbf{Augmented (ours)} &16&72&14&46&56&66&72&\textbf{48.9}\\
\bottomrule
\end{tabular}
\end{table}

\section{PushObj Ablations}
\label{sec:pushobj-ablations}\label{sec:threshold-details}\label{sec:additional-controls}
\label{sec:eval-seeds}\label{sec:replication}
Unless stated otherwise, the experiments in this section use the augmented-data ResNet updated by AdaJEPA on the 350 PushObj tasks with 30 replans.

\paragraph{Trigger threshold.}
\Cref{tab:threshold} complements Figure~\ref{fig:threshold} in the main text with trigger statistics. Raising the upper threshold from 0.15 to 0.60 increases the number of triggered episodes from 90 to 111 and moves the median first trigger from replan 14 to 10, while the number of harms stays at one or two. \Cref{tab:threshold-shape} breaks the results down by shape. With fixed weights, ECP improves both seen shapes (from 74.0\% to 88.0\%) and unseen shapes (from 44.0\% to 51.3\%).

\begin{table}[t]
\centering
\begin{minipage}[t]{\sidewidth{0.53}}
\centering
\captionof{table}{\textbf{Stall-threshold sweep on PushObj.} ECP ($S{+}P$) with AdaJEPA and the Data aug.\ checkpoint, for several upper thresholds $\gamma_{\rm hi}$. Triggered counts episodes with at least one detected stall, and First is the median replan of the first detection.}
\label{tab:threshold}
\small
\setlength{\tabcolsep}{4pt}
\setlength{\tabcolsep}{3pt}
\begin{tabular}{lrrrr}
\toprule
$\gamma_{\rm hi}$ & Success (\%) & Triggered & First & Rescue / harm\\
\midrule
Native &74.9&---&---&---\\
0.15 &76.9&90&14&8 / 1\\
0.30 &77.4&101&12&11 / 2\\
0.45 &77.7&108&11&11 / 1\\
0.60 &77.4&111&10&11 / 2\\
\bottomrule
\end{tabular}
\end{minipage}\hfill
\begin{minipage}[t]{\sidewidth{0.45}}
\centering
\captionof{table}{\textbf{Memory distance and strength.} PushObj success (\%) with memory $S$ only (no goal reweighting) for strengths $\kappa$, measuring memory distances on proprioception alone or on the joint latent. Native success is 74.9\%; the joint latent is better at every strength.}
\label{tab:memory-strength}
\small
\setlength{\tabcolsep}{4pt}
\begin{tabular}{lrrr}
\toprule
Memory distance & $\kappa=0.5$ & $\kappa=2$ & $\kappa=8$\\
\midrule
Proprioceptive &75.1&74.9&75.1\\
Joint latent &\textbf{75.4}&\textbf{76.0}&\textbf{75.7}\\
\bottomrule
\end{tabular}
\end{minipage}
\end{table}
\begin{table*}[t]
\centering
\caption{\textbf{Threshold sweep by PushObj shape.} Success (\%) per shape for native planning and ECP ($S{+}P$) at several thresholds $\gamma_{\rm hi}$. Seen shapes (L, Z, $+$, T) occur in training; unseen shapes (I, Sq., sT) do not.}
\label{tab:threshold-shape}
\small
\begin{tabular*}{\textwidth}{@{\extracolsep{\fill}}ll*{10}{r}@{}}
\toprule
Updates & Planner / $\gamma_{\rm hi}$ & I & L & Sq. & Z & sT & $+$ & T & Seen & Unseen & All\\
\midrule
Frozen & Native & 32 & 72 & 42 & 72 & 58 & 74 & 78 & 74.0 & 44.0 & 61.1\\
 & ECP 0.45 & 46 & 84 & 46 & 92 & 62 & 88 & 88 & 88.0 & 51.3 & 72.3\\
\midrule
AdaJEPA & Native & 52 & 88 & 50 & 94 & 72 & 84 & 84 & 87.5 & 58.0 & 74.9\\
 & ECP 0.15 & 56 & 90 & 50 & 96 & 72 & 86 & 88 & 90.0 & 59.3 & 76.9\\
 & ECP 0.30 & 56 & 92 & 52 & 96 & 70 & 86 & 90 & 91.0 & 59.3 & 77.4\\
 & ECP 0.45 & 54 & 92 & 50 & 98 & 72 & 88 & 90 & 92.0 & 58.7 & 77.7\\
 & ECP 0.60 & 54 & 92 & 50 & 100 & 70 & 86 & 90 & 92.0 & 58.0 & 77.4\\
\bottomrule
\end{tabular*}
\end{table*}

\paragraph{Memory and search.}
\Cref{tab:memory-strength} isolates the memory term by disabling goal reweighting. Memory in the joint latent space outperforms proprioception-only memory (\cref{sec:properties}) at every penalty strength. For the search controls in Table~\ref{tab:timing} in the main text, lookahead search evaluates eight two-step action prefixes, and triggered lookahead runs a ten-step continuation with three interventions spaced four replans apart.

\paragraph{Variability.}
\Cref{tab:eval-seeds,tab:training} separate the effects of evaluation and training randomness. Frozen and LeWM controllers are deterministic across evaluation seeds, whereas AdaJEPA varies because dropout is active during adaptation. Its mean success increases from base data to augmented data, and again with ECP. Across three independently trained checkpoints, the standard deviation of native success is 2--3.5 points. On a disjoint stream of 280 tasks, ECP also improves success with either activation rule, most clearly with first-stall activation.

\begin{table}[t]
\centering
\caption{\textbf{Evaluation-seed variability.} PushObj success (mean $\pm$ standard deviation over three evaluation seeds) on the same tasks. Fixed-weight controllers are deterministic; AdaJEPA varies with the seed but improves with each added component. Aug.\ denotes interaction-biased training.}
\label{tab:eval-seeds}
\small
\begin{tabular}{llr}
\toprule
Controller & Training / planning & Success (\%)\\
\midrule
Frozen (ResNet) & Aug.\ + ECP (ours) & $72.29\pm0.00$\\
LeWM & Aug.\ + ECP (ours) & $66.00\pm0.00$\\
\midrule
AdaJEPA & Base data & $68.76\pm1.41$\\
AdaJEPA & Augmented data & $73.90\pm1.19$\\
AdaJEPA & \textbf{Aug.\ + ECP (ours)} & \textbf{76.86}$\pm1.03$\\
\bottomrule
\end{tabular}
\end{table}
\begin{table}[t]
\centering
\caption{\textbf{Training-seed variability.} Native PushObj success (mean $\pm$ standard deviation) of three Data aug.\ checkpoints trained with different seeds.}
\label{tab:training}
\small
\begin{tabular}{lrr}
\toprule
Tasks / budget & Frozen & AdaJEPA\\
\midrule
350 tasks / 20 replans &$58.57\pm2.16$&$70.19\pm2.33$\\
700 tasks / 30 replans &$57.90\pm3.45$&$71.19\pm2.44$\\
\bottomrule
\end{tabular}
\end{table}

\section{Recovery Analysis and Qualitative Results}
\label{sec:recovery}
This section studies how and when ECP should intervene, and how executions change after a stall. Qualitative examples are paired runs that share the start, goal, and world model.

\subsection{Correction in Action Space}
\label{sec:action-space}
As an alternative to reshaping the latent objective, we offset the executed pusher actions directly. After ten warm-up replans, a trigger fires when the pusher moves less than 10~px over three replans. Each trigger adds five action offsets, each equal to one fifth of the remaining pusher--goal displacement and capped at 15~px, and reweights the goal for three replans. Up to seven interventions are allowed, spaced four replans apart. On two task streams that share 35 target segments and 41 source episodes, this variant improves AdaJEPA by 2.5 and 4.6 points with at most one harm (\cref{tab:action}). Unlike ECP, which uses only latent observations, it requires access to the physical pusher state.

\begin{table}[t]
\centering
\caption{\textbf{Action-space correction.} PushObj success (\%) of AdaJEPA without (Native) and with a bounded pusher offset applied after a physical stall, on two task streams.}
\label{tab:action}
\small
\begin{tabular}{lrrr}
\toprule
Task stream & Native & Action offset & Rescue / harm\\
\midrule
Stream A &74.9&77.4&10 / 1\\
Stream B &74.3&78.9&16 / 0\\
\bottomrule
\end{tabular}
\end{table}

\subsection{Intervention Timing on Rope and Maze}
\label{sec:rope-details}\label{sec:maze-details}
\begin{figure}[t]
\centering
\ifhtml\includegraphics[width=0.7\textwidth]{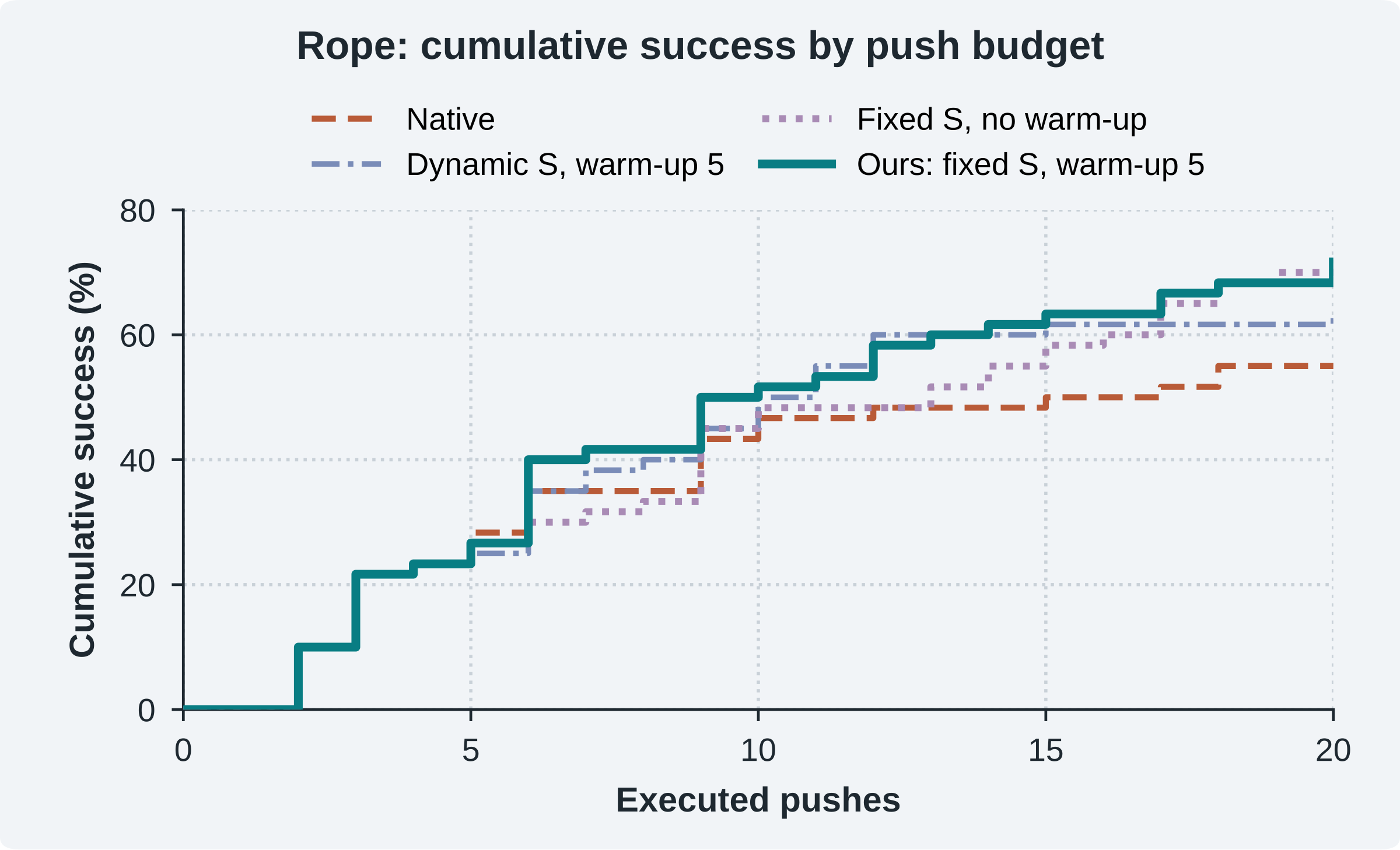}\else\includegraphics{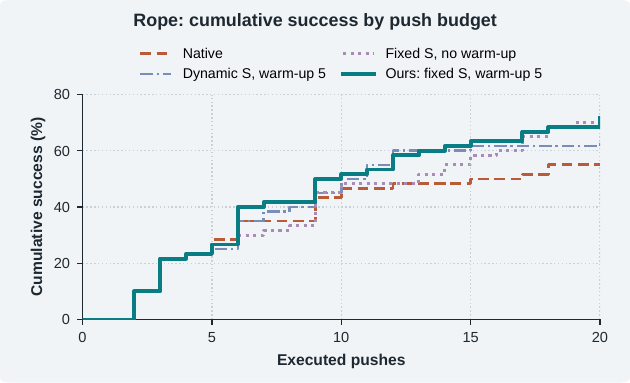}\fi{}
\caption{\textbf{Rope success versus push budget.} Cumulative success over 20 targets and three seeds for the variants in \cref{tab:rope-ablation}.}
\label{fig:rope-budget}
\end{figure}

\paragraph{Rope.}
\Cref{tab:rope-ablation} varies the memory anchor, its strength, and the warm-up. Fixed-strength memory with five warm-up pushes achieves the lowest CD and the highest success. Scaling memories by the current detector weight or anchoring them at earlier frames degrades both metrics, and anchoring at the stalled observation gives a lower CD than earlier frames in every seed. Since the native horizon also sets the replanning frequency, memory variants are compared at a fixed three-push horizon. \Cref{fig:rope-budget} plots cumulative success against the push budget.

\begin{table}[t]
\centering
\caption{\textbf{Rope ablations.} Variants of the stagnation memory (top) and longer native horizons (bottom) for DINO-WM. $H$: pushes predicted and executed per plan; Warm: pushes before memory is used; CD: final Chamfer distance; Succ.: runs with $\text{CD}<0.3$; Pushes counts failures as 20.}
\label{tab:rope-ablation}
\small\setlength{\tabcolsep}{2pt}
\begin{tabular}{lrrrrr}
\toprule
Variant & $H$ & Warm & CD $\downarrow$ & Succ.\ $\uparrow$ & Pushes $\downarrow$\\
\midrule
\multicolumn{6}{l}{\emph{Memory ablations (20 targets, three seeds)}}\\
DINO-WM (native) &3&0&0.6865&55.0\%&12.68\\
Fixed $S$, no warm-up&3&0&0.5518&70.0\%&12.05\\
Dynamic $S$&3&5&0.5720&63.3\%&11.68\\
Fixed $S$, earlier frames&3&5&0.6157&61.7\%&11.98\\
\textbf{DINO-WM + ECP (ours)}&3&5&\textbf{0.4793}&\textbf{71.7\%}&\textbf{11.30}\\
\midrule
\multicolumn{6}{l}{\emph{Native horizon control (20 targets, one seed)}}\\
DINO-WM (native)&3&0&0.7547&50.0\%&14.35\\
DINO-WM (native)&5&0&0.5809&70.0\%&12.75\\
\bottomrule
\end{tabular}
\end{table}

\paragraph{Maze.}
\Cref{tab:maze-controls} varies the correction and its activation rule. With fixed weights, memory alone improves success without any harm, and adding $P$ raises success further to 54\% (nine rescues, three harms). With AdaJEPA, the loss gate removes all harms for every correction, whereas freezing the model at the first stall without any correction loses 11 native successes. With a 50-replan budget (\cref{tab:maze-full}), loss-gated memory reaches 87 successes with six rescues and one harm, while freezing at the first stall reduces success to 60\% ($p=1.05\times10^{-5}$). On medium routes with per-control detection (\cref{tab:maze-medium-threshold}), an upper threshold of 0.30 helps both controllers, and first-stall activation outperforms the loss gate on fresh routes in success, distance, and steps.

\begin{table}[t]
\centering
\caption{\textbf{Maze correction and activation.} Success (\%) and rescue/harm for each correction. Corrections activate at the first stall, after a fixed delay of ten replans, or through the loss gate (\cref{sec:gate}); Freeze stops model updates at activation instead of correcting the objective.}
\label{tab:maze-controls}
\small
\setlength{\tabcolsep}{2.2pt}
\begin{tabular}{lllrr}
\toprule
Updates & Intervention & Activation & Succ.\ $\uparrow$ & Rescue / harm\\
\midrule
Frozen & None &---&48&---\\
& $S$ &First stall&50&2 / 0\\
& $S{+}P$ &First stall&54&9 / 3\\
\midrule
AdaJEPA & None &---&63&---\\
& $S{+}P$ &First stall&66&7 / 4\\
& $S{+}P$ &Fixed delay&61&2 / 4\\
& $S{+}P$ &Loss gate&65&2 / 0\\
& $S$ &Loss gate&66&3 / 0\\
& $P$ &Loss gate&64&1 / 0\\
\midrule
AdaJEPA & Freeze, no $S/P$ &First stall&55&3 / 11\\
& Freeze, no $S/P$ &Loss gate&63&2 / 2\\
\bottomrule
\end{tabular}
\end{table}
\begin{table}[t]
\centering
\caption{\textbf{Maze with longer budgets.} AdaJEPA successes out of 100 tasks within 20 and 50 replans. Rescue/harm and the two-sided McNemar $p$-value compare each variant with native planning at 50 replans; Freeze stops model updates at activation.}
\label{tab:maze-full}
\small
\setlength{\tabcolsep}{2.1pt}
\begin{tabular}{@{}llrrr@{}}
\toprule
Intervention & Activation & 20 / 50 & Rescue / harm & $p$\\
\midrule
None & --- &51 / 82&---&---\\
$S{+}P$ & First stall &50 / 83&5 / 4&1.000\\
$S{+}P$ & Loss gate &52 / 85&4 / 1&0.375\\
$S{+}P$ & Fixed delay &51 / 83&5 / 4&1.000\\
$S$ & Loss gate &53 / 87&6 / 1&0.125\\
$P$ & Loss gate &52 / 84&4 / 2&0.688\\
Freeze, no $S/P$ & First stall &47 / 60&2 / 24&$1.05\!\times\!10^{-5}$\\
Freeze, no $S/P$ & Loss gate &53 / 78&2 / 6&0.289\\
\bottomrule
\end{tabular}
\end{table}
\begin{table}[tb]
\centering
\caption{\textbf{Maze on medium routes.} Successes out of 150 runs (50 routes, three seeds), final goal distance (Dist.), and five-control steps used, averaged over all runs. Act.\ is the memory activation: at the first stall (First) or through the loss gate (Gate). The lower block compares activation rules on a fresh route set.}
\label{tab:maze-medium-threshold}
\footnotesize\setlength{\tabcolsep}{2.6pt}
\begin{tabular}{@{}llrrrr@{}}
\toprule
Controller & Act. & $\gamma_{\rm hi}$ & Success & Dist.\ $\downarrow$ & Steps $\downarrow$ \\
\midrule
\multicolumn{6}{@{}l}{\emph{Threshold comparison}} \\
Frozen & --- & --- & 92/150 & 1.0044 & 15.72 \\
Frozen + $S$ & First & 0.45 & 95/150 & 0.9884 & 15.35 \\
\textbf{\boldmath Frozen + $S$ (ours)} & First & 0.30 & \textbf{97/150} & \textbf{0.9295} & \textbf{15.17} \\
AdaJEPA & --- & --- & 109/150 & 0.8370 & 13.86 \\
AdaJEPA + $S$ & Gate & 0.45 & 114/150 & 0.8188 & 13.66 \\
AdaJEPA + $S$ & Gate & 0.30 & 117/150 & 0.7450 & 13.53 \\
\midrule
\multicolumn{6}{@{}l}{\emph{Activation comparison on fresh routes}} \\
AdaJEPA + $S$ & Gate & 0.30 & 124/150 & 0.6289 & 12.22 \\
\textbf{\boldmath AdaJEPA + $S$ (ours)} & \textbf{First} & 0.30 & \textbf{128/150} & \textbf{0.5601} & \textbf{11.65} \\
\bottomrule
\end{tabular}
\end{table}

\subsection{Post-Trigger Behavior and Qualitative Results}
\label{sec:behavior}\label{sec:renderings}
\begin{figure}[t]
\centering
\ifhtml\includegraphics[width=0.7\textwidth]{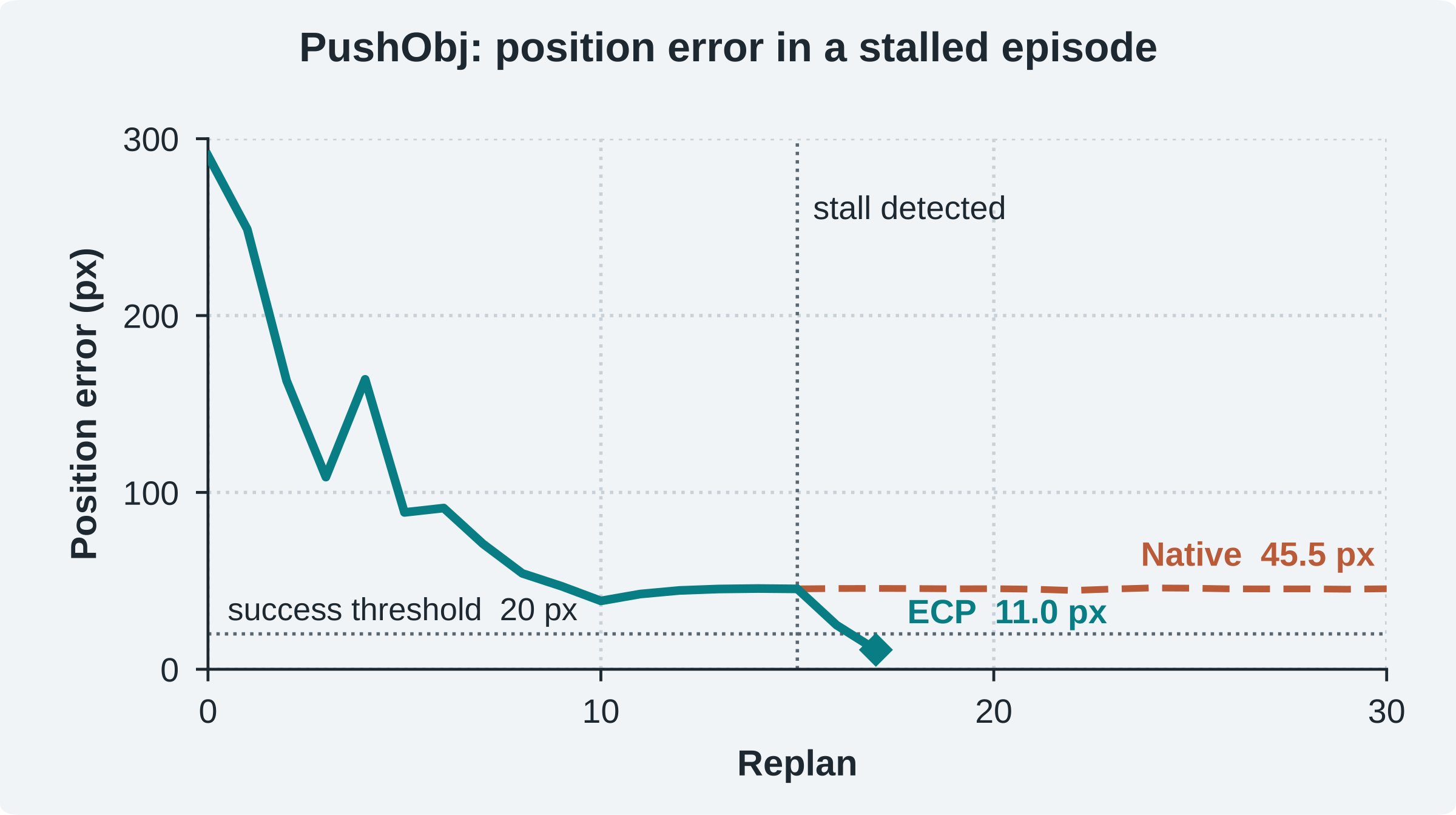}\else\includegraphics{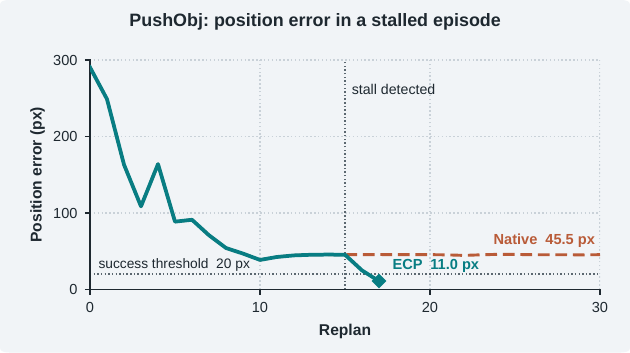}\fi{}
\caption{\textbf{Completing a stalled PushObj episode.} Pusher--object position error of native (dashed) and ECP (solid) planning with the same frozen ResNet world model. The vertical line marks stall detection and the horizontal line the 20-px success threshold; only ECP crosses it, at replan 17.}
\label{fig:push-distance}
\end{figure}

\paragraph{Post-trigger statistics.}
We analyze the frozen augmented-data ResNet with $S{+}P$ (350 tasks, 30 replans, motion thresholds 0.05 and 0.15, detection from replan 10). ECP is triggered in 134 episodes. Three of them trigger at the final replan and have no post-trigger window, leaving 131. Paired runs share the trajectory up to the trigger (\cref{sec:paired}), and simulator states are used only for evaluation. Within three replans, ECP moves the pusher more than 15~px from its stalled position in 50 of these episodes, versus 15 for native planning; within ten replans, it reduces the object's goal distance by more than 5~px or completes the task in 44, versus 1. \Cref{fig:push-distance} shows the position error over time for the episode in Figure~\ref{fig:stall-cases}(a) in the main text.

\begin{figure*}[t]
\centering
\ifhtml\includegraphics[width=1.4\textwidth]{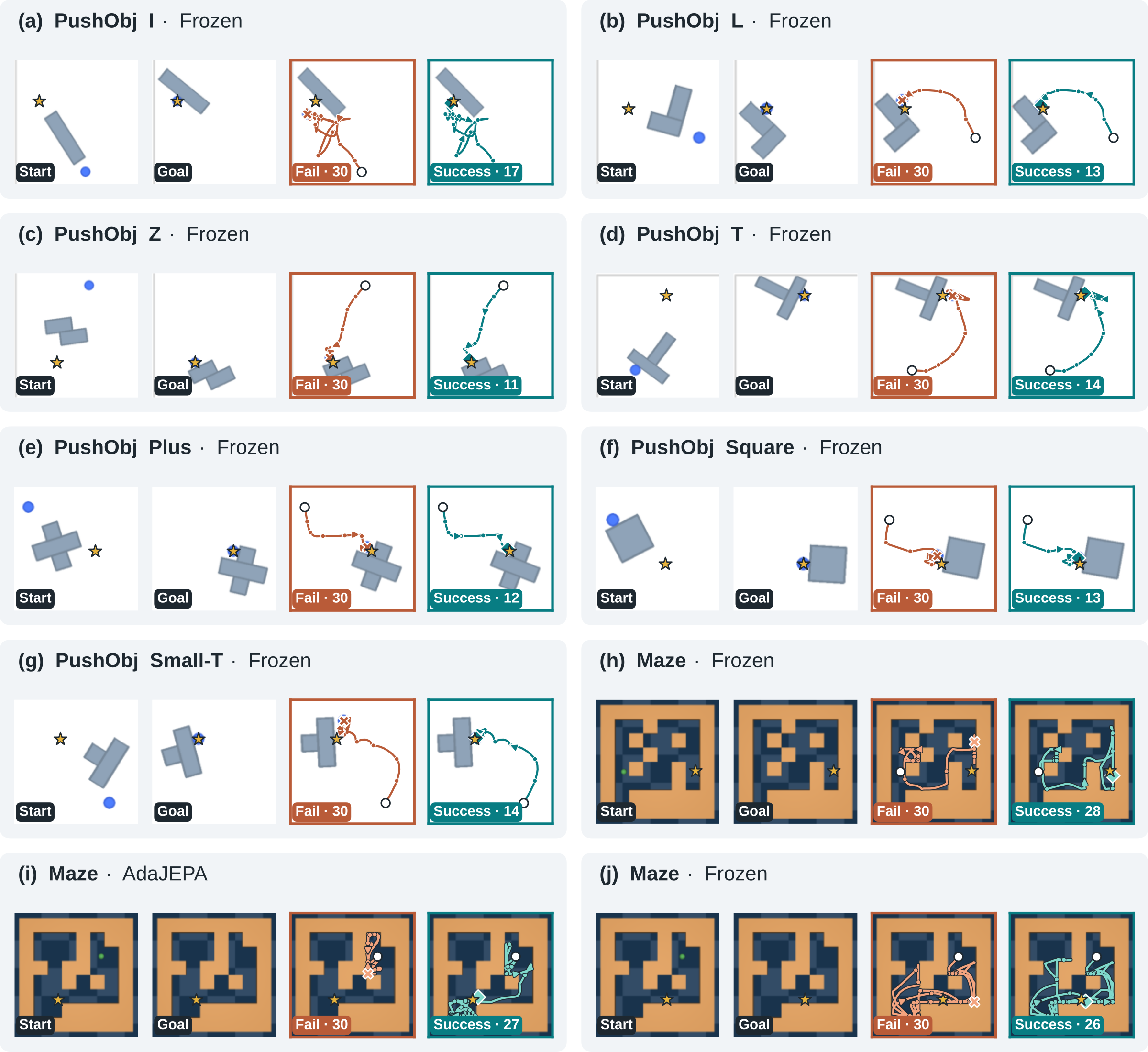}\else\includegraphics[width=\textwidth]{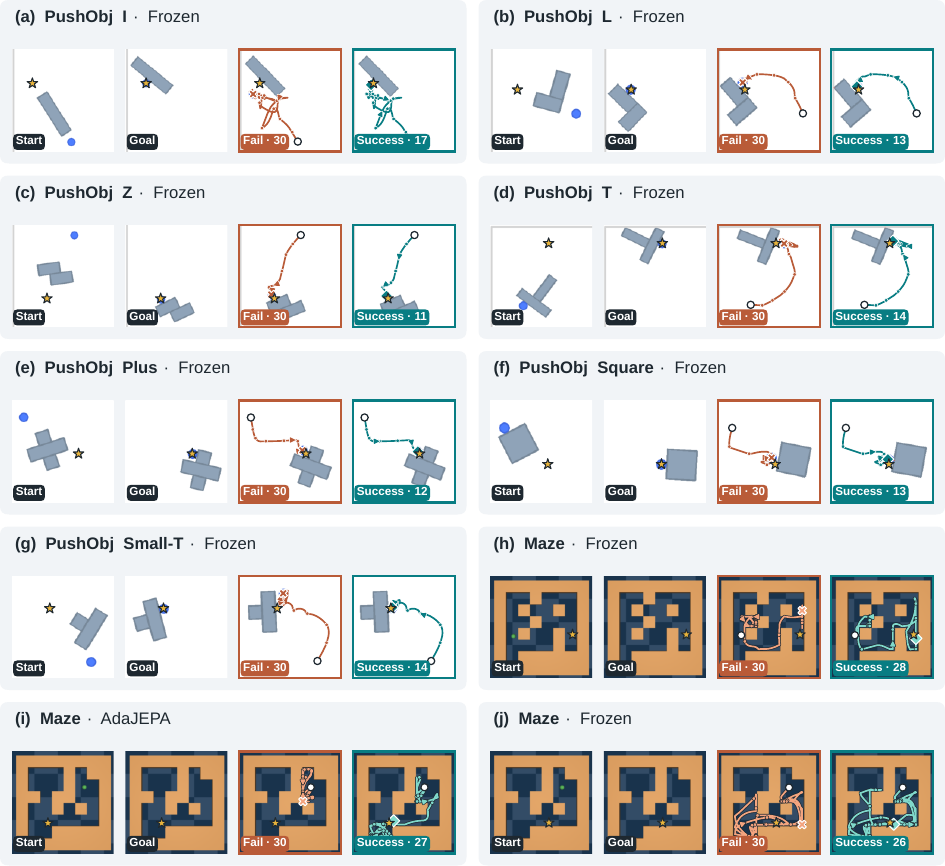}\fi{}
\caption{\textbf{Stall recovery on seven PushObj shapes and three Maze tasks.} Paired runs without and with ECP; panel titles give the shape or task and the world model, and badges give the outcome and the replans used. Paths start at circles and end at crosses (failure) or diamonds (success); stars mark goals and dots mark five-control blocks.}
\label{fig:diverse-execution}
\end{figure*}

\begin{figure*}[t]
\centering
\ifhtml\includegraphics[width=1.4\textwidth]{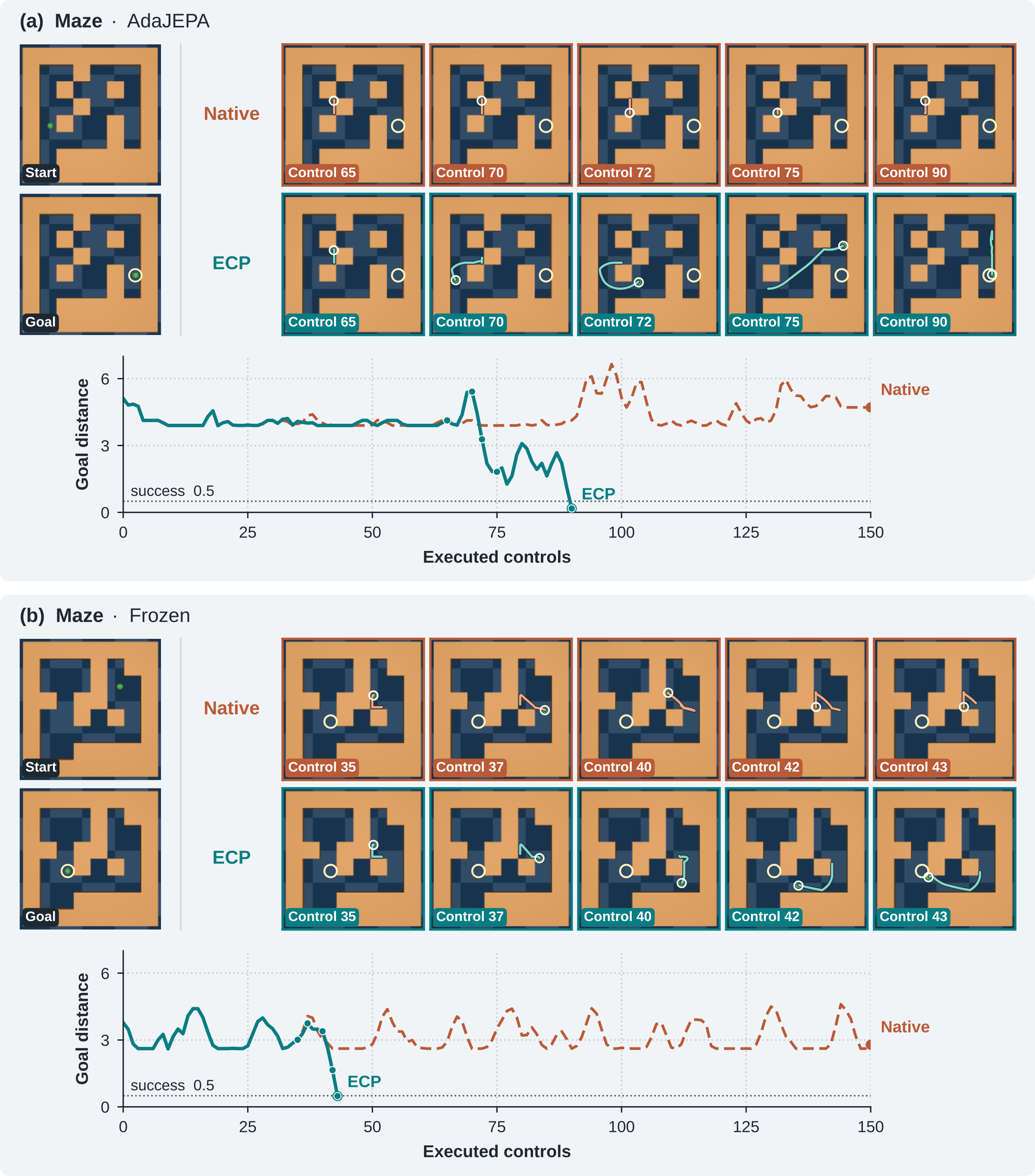}\else\includegraphics[width=\textwidth]{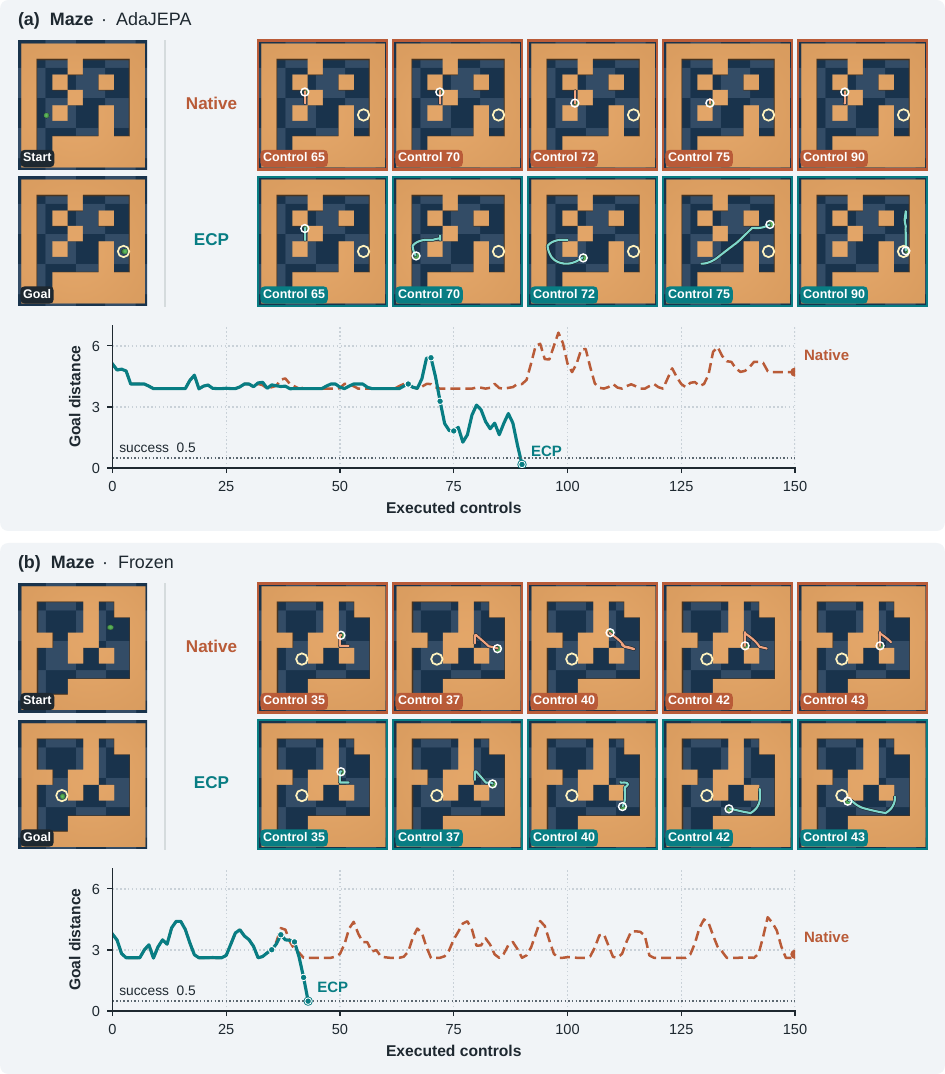}\fi{}
\caption{\textbf{Maze recoveries with adaptive and frozen ResNet world models.} Each row shows five recorded frames from one run, aligned by executed control; trails cover the preceding four controls, the white ring marks the agent, and the pale ring the goal. (a)~With AdaJEPA, ECP briefly moves away from the goal to get around a wall and reaches it at control 90. (b)~With fixed weights, ECP reaches the goal at control 43. Both native runs exhaust their budget.}
\label{fig:maze-detour}
\end{figure*}

\begin{figure*}[t]
\centering
\ifhtml\includegraphics[width=1.4\textwidth]{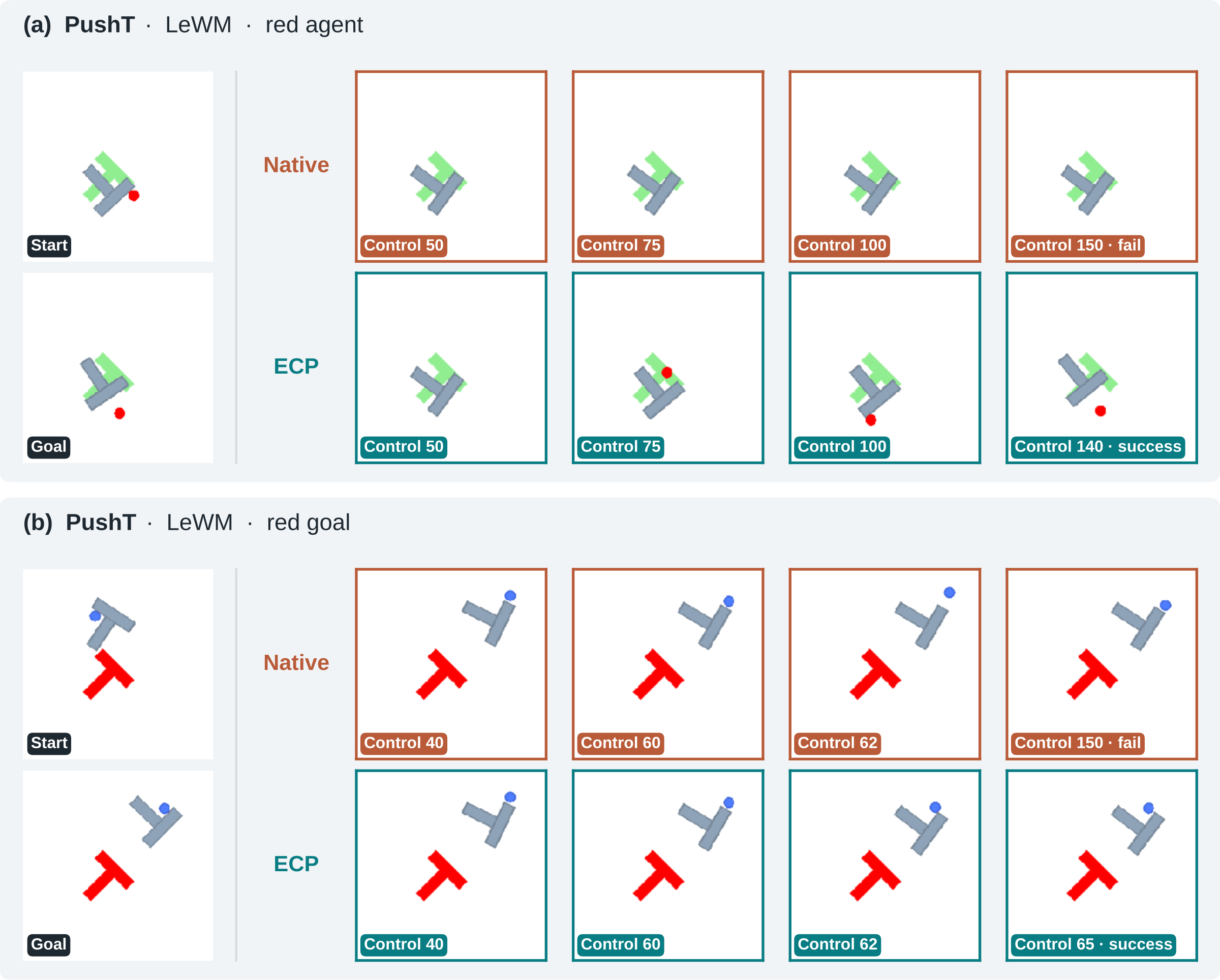}\else\includegraphics[width=\textwidth]{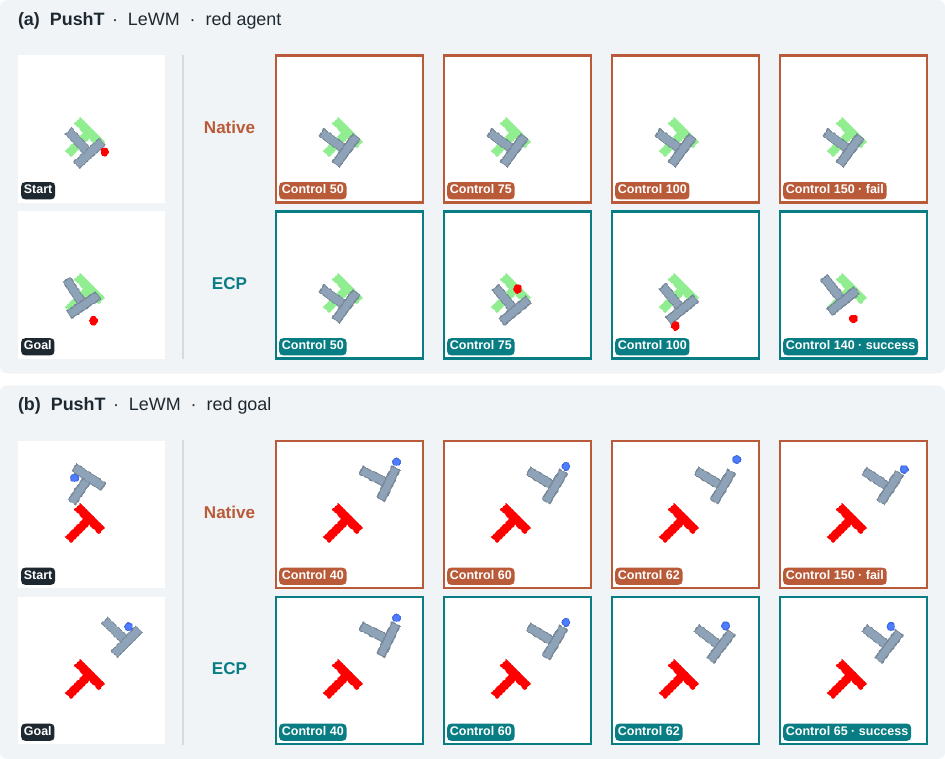}\fi{}
\caption{\textbf{PushT recovery under color shifts.} Paired runs with the same fixed LeWM; the left column shows the shared start and goal, and badges count executed controls. ECP succeeds under both the red-agent and red-goal shifts, while native planning exhausts its budget.}
\label{fig:pusht-rollouts}
\end{figure*}

\begin{figure*}[t]
\centering
\ifhtml\includegraphics[width=1.4\textwidth]{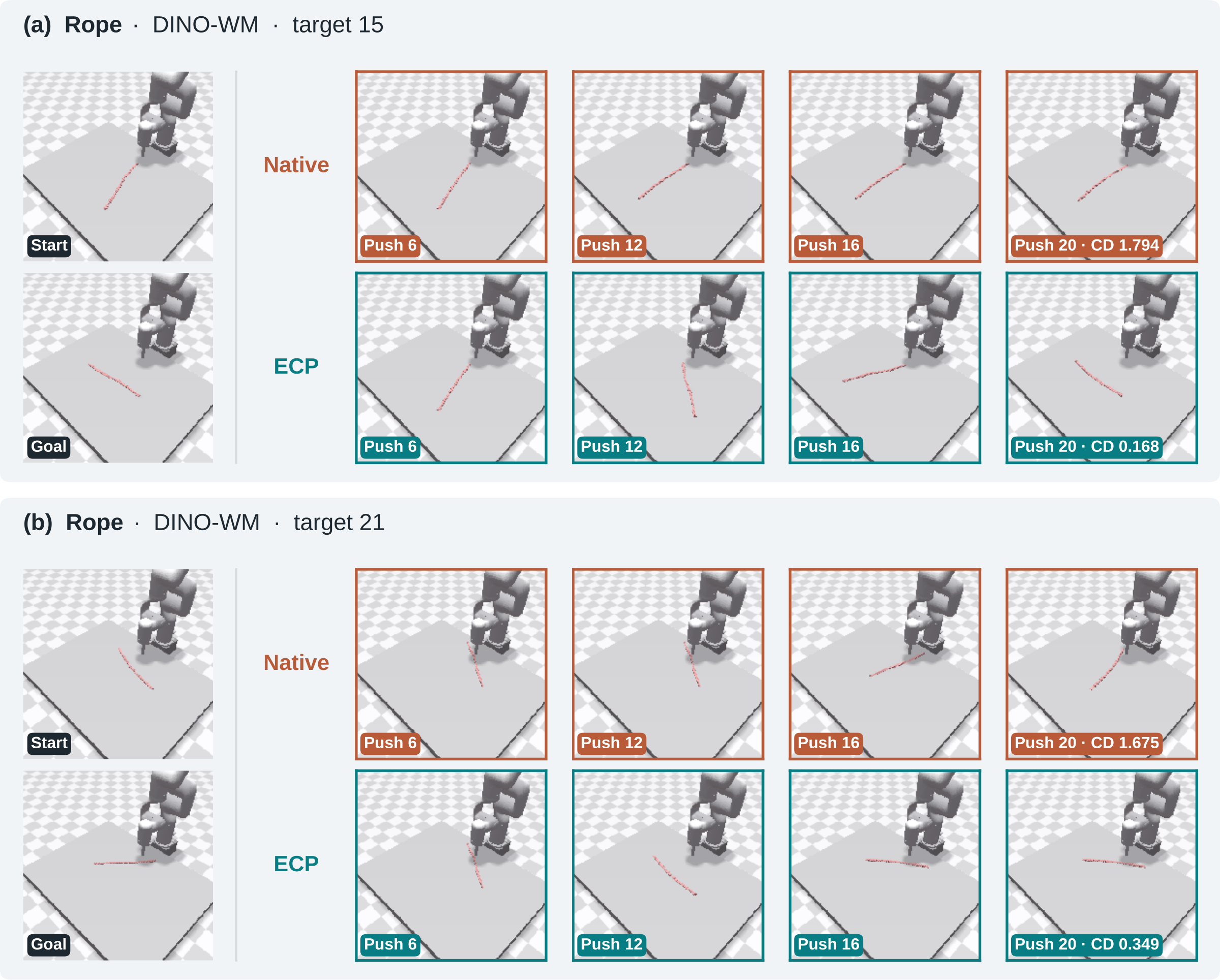}\else\includegraphics[width=\textwidth]{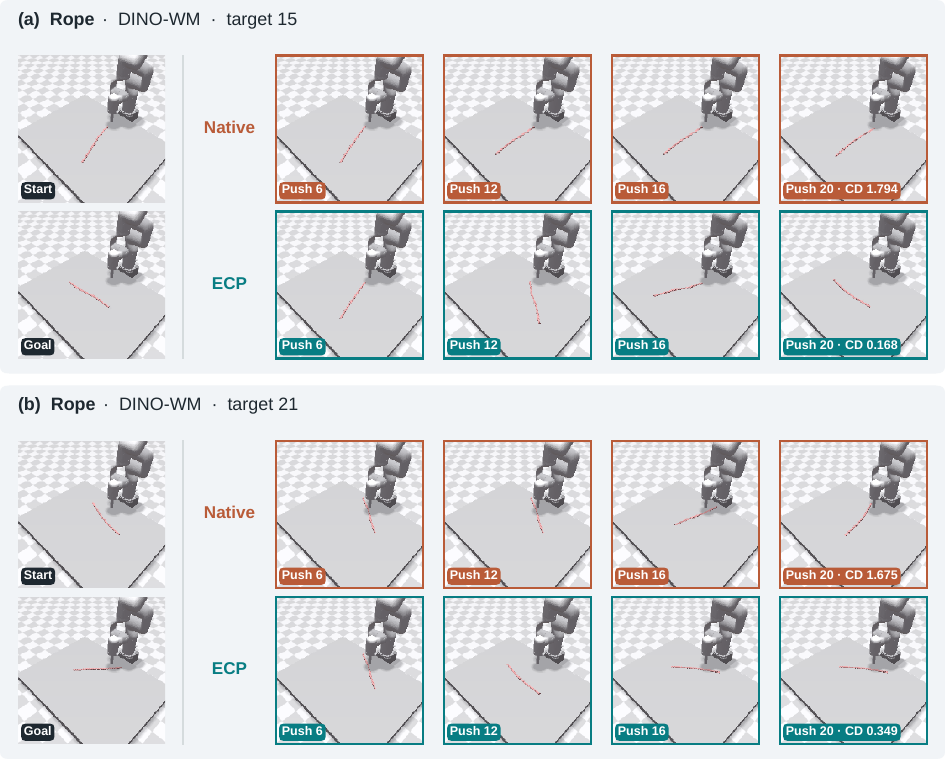}\fi{}
\caption{\textbf{Rope trajectories at matching push counts.} Native DINO-WM and with ECP from the same start and goal (stacked at left); badges give the push count and, at the end of each row, the Chamfer distance (CD) to the goal; and success requires $\text{CD}<0.3$. ECP succeeds in (a); in (b), it lowers CD but both runs fail.}
\label{fig:rope-rollouts}
\end{figure*}

\paragraph{Qualitative results.}
In all figures, brown and teal denote planning without and with ECP; PushT, Maze-detour, and Rope panels show recorded frames, and path panels are rendered from logged Pymunk and MuJoCo states. Across PushObj shapes and Maze layouts (\cref{fig:diverse-execution}), native planning keeps repeating local motion near the object or inside a corridor, whereas ECP changes its approach to the object or leaves the revisited corridor. \Cref{fig:maze-detour,fig:pusht-rollouts,fig:rope-rollouts} show the same recovery for Maze detours, PushT color shifts, and Rope.


\section{Computational Cost}
\label{sec:cost}\label{sec:pending}
Timing uses PyTorch 2.3.0 and CUDA 12.1, with paired ten-task batches run sequentially in alternating order. GPU-synchronized timers include CUDA Graph capture and simulator replay, but exclude model loading and the separate physics audit. Most of the per-replan overhead of ECP lies outside the GD iterations (\cref{tab:cost}). Overall, ECP raises success while reducing mean task time by 12.1\% and total planning time by 10.0\%, and it runs on a single consumer GPU with about 1~GB of peak allocated memory, making it practical to deploy with modest compute.

\begin{table}[h]
\centering
\caption{\textbf{Planning time and GPU memory on PushObj.} Paired runs of the frozen ResNet world model without and with ECP on one RTX 3090. Task time counts failed tasks at the full 30 replans, P95 is the 95th percentile, and memory is the peak reported by PyTorch. ECP adds 21~ms per replan but needs fewer replans.}
\label{tab:cost}
\small
\setlength{\tabcolsep}{3.5pt}
\begin{tabular}{lrr}
\toprule
Metric & Without ECP & With ECP\\
\midrule
Success (\%) &61.14&72.29\\
Mean replans / task &15.59&13.66\\
Planning (ms / replan) &747.24&768.27\\
GD (ms / replan) &747.14&752.39\\
Mean task time (s) &15.25&13.41\\
P95 task time (s) &31.60&32.49\\
Total planning time (s) &4078.45&3672.32\\
Peak allocated memory (GB) &0.883&1.038\\
Peak reserved memory (GB) &1.441&1.577\\
\bottomrule
\end{tabular}
\end{table}

\end{document}